\RequirePackage{fix-cm}
\documentclass[10pt,letterpaper]{article}

\usepackage[T1]{fontenc}
\usepackage[utf8]{inputenc}
\usepackage{newtxtext}
\usepackage{amsmath,newtxmath}
\usepackage{microtype,graphicx,booktabs,xcolor}
\usepackage[letterpaper,textwidth=444bp,top=59bp,bottom=72bp,
  headheight=15pt,headsep=13pt,footskip=37pt]{geometry}
\usepackage{fancyhdr,caption,titlesec}
\usepackage{tikz}
\usetikzlibrary{arrows.meta}
\usepackage[numbers,sort&compress]{natbib}
\usepackage{fontawesome5,accsupp}
\newcommand{\linkicon}[1]{\BeginAccSupp{ActualText={}}#1\EndAccSupp{}}
\usepackage{hyperref}
\definecolor{lagoon}{HTML}{006E68}
\definecolor{linkblue}{HTML}{285B91}
\hypersetup{colorlinks=true,linkcolor=linkblue,citecolor=linkblue,urlcolor=linkblue,
  pdfauthor={Chubin Zhang, Zhibin Wang, He Zhu, Xingrui Yu, Yikai Zhao, Yuhan Chen, Bo An, Lingkai Kong},
  pdftitle={Datum: A Simple yet Surprisingly Strong Baseline for Native Robot-Use Agents}}
\newcommand{\datumname}[2]{\textbf{#1}\,\raisebox{.44em}{\fontsize{7.4}{8}\selectfont #2}}
\newcommand{\datumaff}[2]{\raisebox{.42em}{\fontsize{6.7}{7}\selectfont #1}\,#2}
\newcommand{\authorline}{%
  \datumname{Chubin Zhang}{1,2}\hspace{1.85em}
  \datumname{Zhibin Wang}{1}\hspace{1.85em}
  \datumname{He Zhu}{1,3}\hspace{1.85em}
  \datumname{Xingrui Yu}{4}\\[1.5pt]
  \datumname{Yikai Zhao}{5}\hspace{1.85em}
  \datumname{Yuhan Chen}{2}\hspace{1.85em}
  \datumname{Bo An}{2}\hspace{1.85em}
  \datumname{Lingkai Kong}{1,\textdagger}}
\newcommand{\affiliationline}{%
  \datumaff{1}{The University of Hong Kong}\hspace{1.38em}
  \datumaff{2}{Nanyang Technological University}\\[1pt]
  \datumaff{3}{Peking University}\hspace{1.38em}
  \datumaff{4}{A*STAR, Singapore}\hspace{1.38em}
  \datumaff{5}{Sun Yat-sen University}}
\newcommand{\contactline}{\textsuperscript{\textdagger}\,Corresponding author\enspace
  \href{mailto:lingkaikong@hku.hk}{\texttt{lingkaikong@hku.hk}}}
\newcommand{\projecturl}{https://bennidict23.github.io/Datum-4B/}
\newcommand{\codeurl}{https://github.com/bennidict23/Datum-4B}

\titleformat{\section}{\fontsize{14}{16}\selectfont\bfseries}{\thesection}{.75em}{}
\titlespacing*{\section}{0pt}{11pt}{3pt}
\titleformat{\subsection}{\fontsize{11.6}{14}\selectfont\bfseries}{\thesubsection}{.7em}{}
\titlespacing*{\subsection}{0pt}{8pt}{2pt}
\newlength{\figuretextsep}
\newenvironment{inlinefigure}{%
  \par\addvspace{\figuretextsep}%
  \noindent\begin{minipage}{\linewidth}%
    \captionsetup{type=figure}%
    \centering
}{%
  \end{minipage}\par\addvspace{\figuretextsep}%
}
\newcommand{\paperfigure}[4][]{%
  \begin{inlinefigure}
    \begin{tikzpicture}[x=1bp,y=-1bp]
      \node[anchor=north west,inner sep=0pt,outer sep=0pt] at (0,0)
        {\includegraphics[width=\linewidth]{figures/#2.pdf}};
      \begin{scope}[overlay]#1\end{scope}
    \end{tikzpicture}\par
    \caption{#4}\label{fig:#3}%
  \end{inlinefigure}}
\newcommand{\datumoverview}{%
  \paperfigure{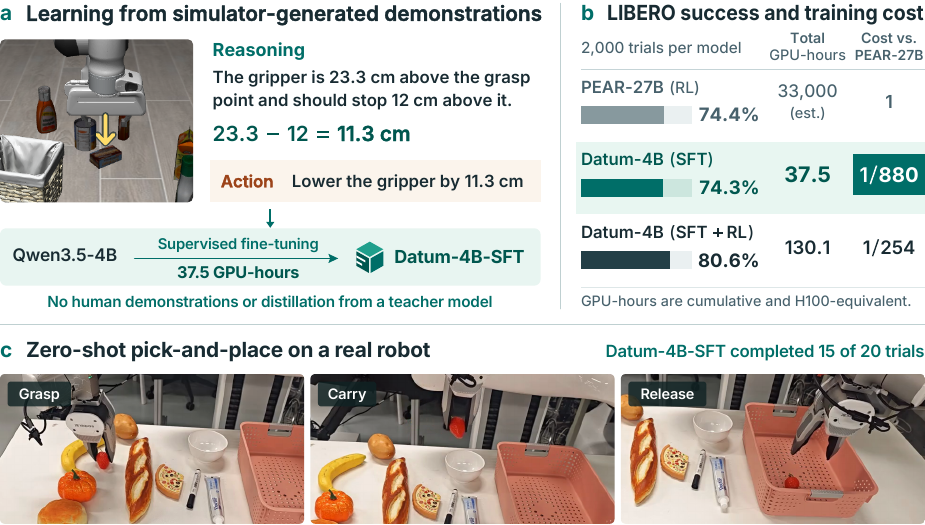}{overview}{%
    \textbf{Efficient training of native robot-use agents with Datum.} (a) A script uses the simulator state to generate both the reasoning and the robot command. The example shows only the vertical motion. (b) With supervised fine-tuning alone, Datum-4B matches PEAR-27B~\cite{pear} on LIBERO using about $1/880$ of PEAR's estimated training compute (\hyperref[app:pear-cost]{Appendix~\ref*{app:cost}, ``PEAR training cost''}). (c) Trained on a simulated Franka, Datum-4B-SFT completes 15 of 20 zero-shot pick-and-place trials on a real arm of a different design.}}

\newcommand{\datuminteraction}{%
  \begin{inlinefigure}
  \begin{tikzpicture}[x=1bp,y=1bp,font=\sffamily\fontsize{8.2}{9.5}\selectfont,
      every node/.style={inner sep=0pt},
      panel/.style={rounded corners=3bp,line width=.55pt},
      inputbox/.style={panel,draw=linkblue!48,fill=linkblue!4},
      inputlabel/.style={anchor=west,text=linkblue},
      flow/.style={-{Stealth[length=4.3bp,width=4bp]},line width=.85pt,draw=lagoon}]
    \draw[inputbox] (0,75) rectangle (182,102);
    \node[inputlabel] at (7,94) {\bfseries System prompt $c_r$};
    \node[anchor=west] at (7,83) {\textquotedblleft Specify relative movements in centimeters.\textquotedblright};
    \draw[inputbox] (0,44) rectangle (182,71);
    \node[inputlabel] at (7,63) {\bfseries Task instruction $g$};
    \node[anchor=west] at (7,52) {\textquotedblleft Pick up the box.\textquotedblright};
    \draw[inputbox] (0,0) rectangle (182,40);
    \begin{scope}
      \clip[rounded corners=1bp] (3,3) rectangle (37,37);
      \node[anchor=north west] at (-56.13,62.87) {\includegraphics[width=274.96bp]{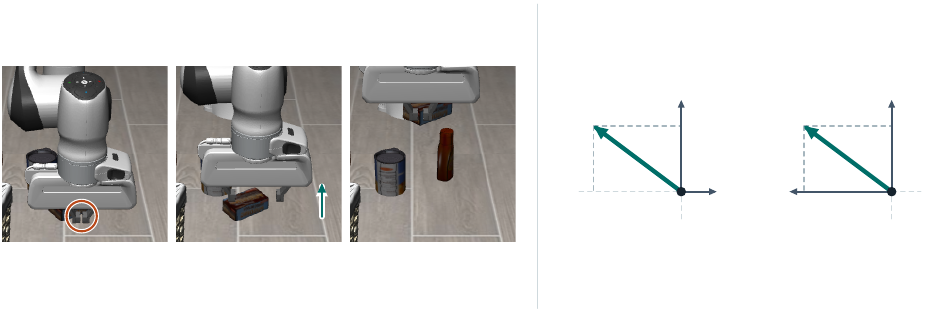}};
    \end{scope}
    \node[inputlabel] at (43,31) {\bfseries Observation $o_t$};
    \node[anchor=west,align=left] at (43,15) {External and wrist camera images\\Gripper pose and finger separation};
    \draw[flow] (183,88.5) -- (201,74);
    \draw[flow] (183,57.5) -- (201,57.5);
    \draw[flow] (183,20) -- (201,36);
    \fill[lagoon,rounded corners=3bp] (203,26) rectangle (242,84);
    \node[text=white] at (222.5,55) {\large\bfseries VLM};
    \draw[flow] (243,55) -- (256,55);
    \draw[panel,draw=lagoon!58,fill=lagoon!4] (258,18) rectangle (343,92);
    \node[text=lagoon] at (300.5,81) {\bfseries Text command $y_t$};
    \draw[lagoon!32,thin] (264,72.5) -- (337,72.5);
    \node at (300.5,61) {$\Delta x=-2.4$ cm};
    \node at (300.5,47) {$\Delta y=+1.8$ cm};
    \node at (300.5,30) {Keep gripper open};
    \draw[flow] (344,55) -- (356,55);
    \draw[panel,draw=black!36,fill=black!2] (358,18) rectangle (442,92);
    \node at (400,81) {\bfseries Physical action $a_t$};
    \draw[black!22,thin] (364,72.5) -- (436,72.5);
    \draw[black!45,line width=.55pt,-{Stealth[length=3bp]}] (376,39) -- (427,39);
    \draw[black!45,line width=.55pt,-{Stealth[length=3bp]}] (409,35) -- (409,66);
    \node[anchor=west] at (428,39) {\scriptsize $+x$};
    \node[anchor=west] at (412,64) {\scriptsize $+y$};
    \draw[black!35,thin,densely dashed] (381,39) -- (381,60) -- (409,60);
    \draw[lagoon,line width=1.6pt,-{Stealth[length=5bp,width=5bp]}] (409,39) -- (381,60);
    \fill[black!75] (409,39) circle[radius=1.65bp];
    \node at (400,26) {Top view};
    \draw[flow,rounded corners=3bp] (400,17) -- (400,-12) -- (91,-12) -- (91,-1);
    \node[fill=white,text=lagoon,inner xsep=6bp] at (245,-12) {\bfseries Next observation $o_{t+1}$};
    \pgfresetboundingbox
    \path[use as bounding box] (0,-18) rectangle (442,103);
  \end{tikzpicture}\par
  \caption{\textbf{One step of native robot control.} The system prompt includes a description $c_r$ of the action representation $r$, here a displacement in centimeters along the robot's base axes. The task instruction $g$ specifies the goal. Given the observation $o_t$, the vision--language model (VLM) issues a command $y_t$ to correct a missed grasp. The controller executes the motion $a_t$ shown from above, and the updated images and gripper state form $o_{t+1}$.}\label{fig:interaction}
  \end{inlinefigure}}

\newcommand{\datumprobe}{%
  \paperfigure[{%
    \fill[white] (316,0) rectangle (444,12.2);
    \node[anchor=east,inner sep=0pt,font=\sffamily\bfseries\fontsize{8.9}{10}\selectfont,text=black!75] at (443.5,5.9) {PEAR-27B $\cdot$ 93};
  }]{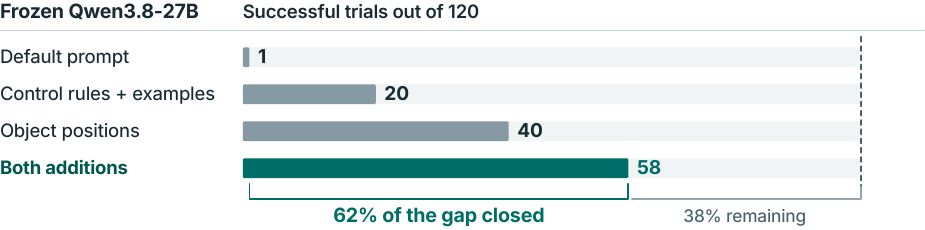}{probe}{%
    \textbf{Prompting Qwen3.8-27B without updating its weights.} Each bar counts successes on the same 120 LIBERO episodes. We supplement the default prompt with control rules and two worked examples, object positions from the simulator, or both. The combined prompt closes $(58-1)/(93-1)\approx 62\%$ of the gap to PEAR-27B.}}

\RequirePackage{accsupp}
\newsavebox{\datumCameraSheet}
\newsavebox{\datumApproachSheet}
\newcommand{\datumPrepareSheet}[2]{%
  \sbox{#1}{\includegraphics[width=444bp]{figures/#2.pdf}}%
  \ifdefined\pdfxform
    \edef\datumCameraHeight{\the\ht#1}%
    \immediate\pdfxform#1%
    \immediate\pdfobj stream attr {%
      /Type /Pattern /PatternType 1 /PaintType 1 /TilingType 1
      /BBox [0 0 444 320] /XStep 444 /YStep 320
      /Resources << /XObject << /PhotoSheet \the\pdflastxform\space 0 R >> >>%
    }{q /PhotoSheet Do Q}%
    \edef\datumPhotoPattern{\the\pdflastobj}%
    \sbox{#1}{\pdfliteral{q /Pattern cs /Photo scn 0 0 444 320 re f Q}%
      \rule{0pt}{\datumCameraHeight}\hspace{444bp}}%
    \immediate\pdfxform resources {%
      /Pattern << /Photo \datumPhotoPattern\space 0 R >>}#1%
    \sbox{#1}{\pdfrefxform\pdflastxform}%
  \fi}
\newcommand{\datumTargetRow}[7]{%
  \begin{scope}[shift={(0,#1)}]
    \fill[cmdink!6,rounded corners=2bp] (151,-7.4) rectangle (444,7.4);
    \node[field,text=cmdink] at (155,2.9) {Command};
    \node[detail,text=#6] at (208,2.9) {\texttt{x} $=#2$};
    \node[detail,text=#6] at (263,2.9) {\texttt{y} $=#3$};
    \node[detail,text=#7] at (318,2.9) {\texttt{z} $=#4$};
    \node[detail,text=#7] at (378,2.9) {\texttt{width} $=#5$};
  \end{scope}}
\newcommand{\datumsupervision}{%
  \begin{figure}[!t]
  \centering
  \datumPrepareSheet{\datumApproachSheet}{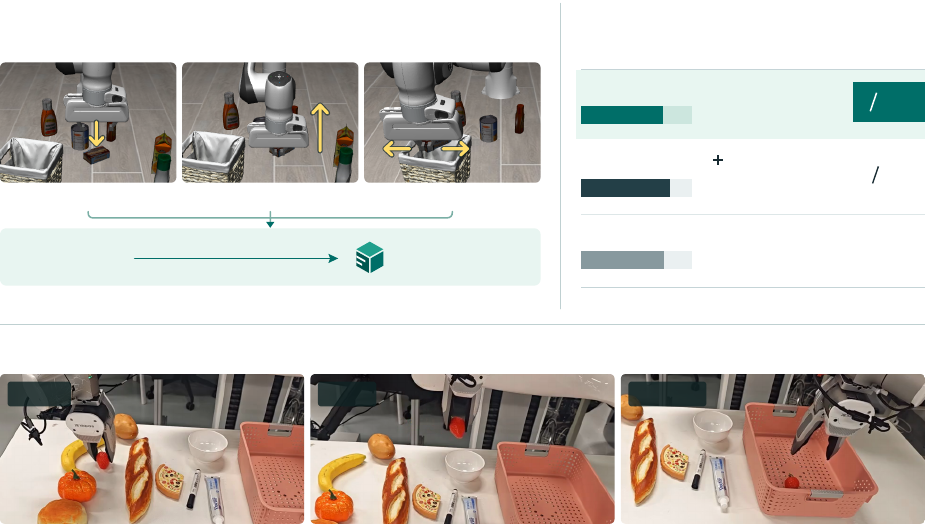}%
  \datumPrepareSheet{\datumCameraSheet}{fig3-supervision}%
  \definecolor{cmdink}{HTML}{994315}
  \definecolor{toolink}{HTML}{354757}
  \begin{tikzpicture}[x=1bp,y=-1bp,inner sep=0pt,outer sep=0pt,
    font=\sffamily\fontsize{8.6}{10.3}\selectfont,
    paneltitle/.style={anchor=base west,font=\sffamily\bfseries\fontsize{9.5}{10.5}\selectfont},
    field/.style={anchor=base west,font=\sffamily\bfseries\fontsize{8.4}{10}\selectfont},
    detail/.style={anchor=base west},
    smallnote/.style={font=\sffamily\fontsize{7.7}{9.1}\selectfont},
    panelletter/.style={circle,fill=lagoon,minimum size=11.6bp,text=white,font=\sffamily\bfseries\fontsize{8.3}{9.1}\selectfont},
    tick/.style={toolink!80,line width=.58bp,-{Stealth[length=3bp,width=2.8bp]}},
    move/.style={lagoon,line width=1.5bp,-{Stealth[length=4.8bp,width=4.2bp]}},
    filmarrow/.style={lagoon,line width=.85bp,-{Stealth[length=3bp,width=2.8bp]}},
    divider/.style={toolink!26,line width=.48bp}]
    \draw[divider] (15,68) -- (444,68);
    \draw[divider] (15,134) -- (444,134);
    \foreach \top/\bot in {1/63,74/129,140/199}{\draw[divider] (146,\top) -- (146,\bot);}
    \draw[lagoon!66,line width=.95bp,rounded corners=3bp,-{Stealth[length=3.6bp]}] (6.1,7) -- (6.1,142.8) -- (16.7,142.8);
    \draw[lagoon!66,line width=.95bp,rounded corners=3bp,-{Stealth[length=3.6bp]}] (6.1,68) -- (6.1,76.6) -- (16.7,76.6);
    \node[panelletter] at (6.1,7) {a};
    \node[paneltitle] at (16.5,10) {Base demonstration};
    \foreach \offset/\cropx/\stepname in {15/16/Approach,59.5/108.6/Lift,104/180.6/Release}{%
      \begin{scope}[shift={(\offset,0)}]
        \begin{scope}
          \clip[rounded corners=1.6bp] (0,15.6) rectangle (36,52.1);
          \node[anchor=north west] at ({-.667*\cropx},{15.6-.667*31}) {%
            \BeginAccSupp{method=escape,ActualText={\stepname.}}%
            \resizebox{296.148bp}{!}{\usebox{\datumApproachSheet}}%
            \EndAccSupp{}};
        \end{scope}
        \node[smallnote] at (18,59.2) {\stepname};
      \end{scope}}
    \draw[filmarrow] (52.2,34) -- (58.3,34);
    \draw[filmarrow] (96.7,34) -- (102.8,34);
    \node[field,text=linkblue] at (155,8) {Template};
    \node[detail] at (208,8) {The offset to the grasp point is \textcolor{linkblue}{\texttt{(\{gx\}, \{gy\}, \{gz\})}} cm.};
    \node[detail] at (208,18.3) {I move the open gripper to \textcolor{linkblue}{\texttt{\{height\}}} cm above it.};
    \node[field,text=lagoon] at (155,31.8) {Reasoning};
    \node[detail] at (208,31.8) {The offset to the grasp point is \textcolor{lagoon}{$(9.8,-1.6,-23.3)$} cm.};
    \node[detail] at (208,42.1) {I move the open gripper to \textcolor{lagoon}{\textbf{12}} cm above it.};
    \datumTargetRow{56}{9.8}{-1.6}{-11.3}{0}{cmdink}{cmdink}
    \node[panelletter] at (23.5,76.6) {b};
    \node[paneltitle] at (33,79.8) {Augmentation 1};
    \node[smallnote,anchor=base west] at (16.5,89.8) {Varying the action representation};
    \foreach \ox/\turn in {22/0,105/1}{%
      \begin{scope}[shift={(\ox,109.7)}]
        \draw[tick] (0,0) -- (0,-15.8);
        \ifnum\turn=0
          \draw[tick] (0,0) -- (36,0);
          \node[smallnote] at (9,-12.5) {$+y$};
          \node[smallnote] at (43,-2) {$+x$};
        \else
          \draw[tick] (0,0) -- (-20,0);
          \node[smallnote] at (9,-12.5) {$+x$};
          \node[smallnote] at (-16.5,-6) {$+y$};
        \fi
        \draw[move] (0,0) -- (31,5.061);
        \fill[toolink] (0,0) circle[radius=1.5bp];
      \end{scope}}
    \node[smallnote] at (43,123.8) {Default axes};
    \node[smallnote] at (110.5,123.8) {Axes rotated $90^\circ$};
    \draw[toolink!18,line width=.45bp] (75,95) -- (75,128);
    \node[field,text=linkblue] at (155,77) {Template};
    \node[detail] at (208,77) {The original $+x$ maps to \textcolor{linkblue}{\texttt{\{axis1\}}} and $+y$ to \textcolor{linkblue}{\texttt{\{axis2\}}}.};
    \node[detail] at (208,87.3) {The horizontal displacement is \textcolor{linkblue}{\texttt{(\{value1\}, \{value2\})}} cm.};
    \node[field,text=lagoon] at (155,100.2) {Reasoning};
    \node[detail] at (208,100.2) {The original $+x$ maps to \textcolor{lagoon}{$-y$} and $+y$ to \textcolor{lagoon}{$+x$}.};
    \node[detail] at (208,110.5) {The horizontal displacement is \textcolor{lagoon}{$(-1.6,-9.8)$} cm.};
    \datumTargetRow{122.4}{-1.6}{-9.8}{-11.3}{0}{cmdink}{toolink}
    \node[panelletter] at (23.5,142.8) {c};
    \node[paneltitle] at (33,146) {Augmentation 2};
    \node[smallnote,anchor=base west] at (16.5,156) {Generating recovery examples};
    \foreach \offset/\cropx/\stepname in {15/1.6/Miss,59.5/83.8/Correction,104/166/Regrasp}{%
      \begin{scope}[shift={(\offset,0)}]
        \begin{scope}
          \clip[rounded corners=1.6bp] (0,159) rectangle (36,191);
          \node[anchor=north west] at ({-.466*\cropx},{159-.466*42.5}) {%
            \BeginAccSupp{method=escape,ActualText={\stepname.}}%
            \resizebox{206.904bp}{!}{\usebox{\datumCameraSheet}}%
            \EndAccSupp{}};
        \end{scope}
        \node[smallnote] at (18,197.5) {\stepname};
      \end{scope}}
    \draw[filmarrow] (52.2,175) -- (58.3,175);
    \draw[filmarrow] (96.7,175) -- (102.8,175);
    \node[field,text=linkblue] at (155,143.5) {Template};
    \node[detail] at (208,143.5) {I missed the \textcolor{linkblue}{\texttt{\{object\}}}, so I am holding nothing.};
    \node[detail] at (208,153.8) {I reopen the fingers and raise the gripper \textcolor{linkblue}{\texttt{\{height\}}} cm.};
    \node[field,text=lagoon] at (155,167.4) {Reasoning};
    \node[detail] at (208,167.4) {I missed the \textcolor{lagoon}{chocolate pudding}, so I am holding nothing.};
    \node[detail] at (208,177.7) {I reopen the fingers and raise the gripper \textcolor{lagoon}{\textbf{5}} cm.};
    \datumTargetRow{191}{0}{0}{5.0}{+1}{toolink}{cmdink}
    \pgfresetboundingbox
    \path[use as bounding box] (0,0) rectangle (444,201);
  \end{tikzpicture}\par
  \caption{\textbf{Augmenting scripted demonstrations.} (a) A script uses simulator measurements to fill a reasoning template and generate a command. (b) We vary the action representation to show how different commands can express the same physical movement. (c) We perturb scripted actions to show how to recognize and correct errors such as a missed grasp. Appendix~\ref{app:target-examples} gives the templates and full commands. Offsets are in cm. For \texttt{width}, $+1$ opens the gripper and 0 means no change.}\label{fig:supervision}
  \end{figure}}

\newcommand{\datumtransfer}{%
  \begin{figure}[!t]
  \centering
  \definecolor{proVLA}{HTML}{B5582A}
  \definecolor{proPEAR}{HTML}{636C79}
  \definecolor{proSFT}{HTML}{3068A7}
  \begin{tikzpicture}[x=1bp,y=1bp,font=\sffamily\fontsize{8.4}{9.6}\selectfont,
    every node/.style={inner sep=0pt,outer sep=0pt},
    head/.style={anchor=base,font=\sffamily\bfseries\fontsize{9.1}{10.2}\selectfont},
    score/.style={anchor=south,font=\sffamily\fontsize{6.65}{7.5}\selectfont},
    delta/.style={anchor=south,font=\sffamily\bfseries\fontsize{7.6}{8.5}\selectfont},
    group/.style={anchor=base,font=\sffamily\fontsize{7.7}{8.6}\selectfont},
    tick/.style={anchor=east,text=black!72,font=\sffamily\fontsize{7.5}{8.6}\selectfont}]
    \node[anchor=west] at (0,104) {\bfseries Success rate (\%)};
    \node[head] at (91,87) {\textcolor{lagoon}{(a)}\enspace Overall success};
    \node[head] at (249,87) {\textcolor{lagoon}{(b)}\enspace Unseen task};
    \node[head] at (381,87) {\textcolor{lagoon}{(c)}\enspace Unseen layout};
    \foreach \v in {40,60,80,100}{
      \node[tick] at (13,{74*(\v-40)/60}) {\v};
      \draw[black!17,line width=.4pt] (17,{74*(\v-40)/60}) -- (165,{74*(\v-40)/60});}
    \foreach \v in {0,50,100}{
      \node[tick] at (183,{.74*\v}) {\v};
      \foreach \xl/\xr in {186/312,318/444}{\draw[black!17,line width=.4pt] (\xl,{.74*\v}) -- (\xr,{.74*\v});}}
    \foreach \xl/\xr in {17/165,186/312,318/444}{\draw[black!55,line width=.5pt] (\xl,0) -- (\xr,0);}
    \foreach \xx/\condition in {42/LIBERO,91/LIBERO-Plus,140/LIBERO-Pro}{
      \node[group] at (\xx,-10.5) {\condition};}
    \foreach \ink/\firstval/\plusval/\lastval/\lefty/\middley/\righty/\kind/\keyx/\model in {
      proVLA/96.9/85.7/53.3/70.2/62.8/14/0/80/{$\pi_{0.5}$ (VLA)},
      proPEAR/74.4/60.3/61.8/43/18/23/1/154/{PEAR-27B},
      proSFT/74.3/63.6/63.4/34.1/35/31.5/2/235/{Datum-4B-SFT},
      lagoon/80.6/73.2/68.3/51.9/47.1/40/3/334/{Datum-4B-SFT+RL}}{
      \coordinate (std) at (42,{74*(\firstval-40)/60});
      \coordinate (pluspt) at (91,{74*(\plusval-40)/60});
      \coordinate (propt) at (140,{74*(\lastval-40)/60});
      \coordinate (keypt) at ({\keyx+10},104);
      \node[anchor=west] at ({\keyx+24},104) {\model};
      \ifnum\kind=1
        \draw[\ink,line width=1.25pt,dash pattern=on 3pt off 1.5pt] (std) -- (pluspt) -- (propt) (\keyx,104) -- ++(20,0);
      \else
        \draw[\ink,line width=1.35pt,line join=round] (std) -- (pluspt) -- (propt) (\keyx,104) -- ++(20,0);
      \fi
      \draw[\ink,line width=.52pt] (35.5,\lefty) -- (std) (propt) -- (146.5,\righty);
      \foreach \pt in {std,pluspt,propt,keypt}{
        \begin{scope}[shift={(\pt)}]
          \ifcase\kind\relax
            \fill[\ink] (0,3) -- (2.9,-2) -- (-2.9,-2) -- cycle;
          \or
            \draw[\ink,line width=.85pt,fill=white] (-2.45,-2.45) rectangle (2.45,2.45);
          \or
            \fill[\ink] (0,0) circle[radius=1.85bp];
          \or
            \fill[\ink] (0,3) -- (3,0) -- (0,-3) -- (-3,0) -- cycle;
          \fi
        \end{scope}}
      \begin{scope}[every node/.append style={font=\sffamily\bfseries\fontsize{7.25}{8}\selectfont,text=\ink!88!black}]
        \node[anchor=east] at (34,\lefty) {\firstval};
        \node at (91,\middley) {\plusval};
        \node[anchor=west] at (148,\righty) {\lastval};
      \end{scope}}
    \foreach \xx/\ink/\model/\baseval/\proval/\loss in {
      201/proVLA/{$\pi_{0.5}$}/96.9/0.75/96.2,
      233/proPEAR/PEAR/74.4/53.6/20.8,
      265/proSFT/SFT/74.3/65.2/9.1,
      297/lagoon/{SFT+RL}/80.6/61.6/19.0,
      333/proVLA/{$\pi_{0.5}$}/96.9/20.8/76.1,
      365/proPEAR/PEAR/74.4/60.7/13.7,
      397/proSFT/SFT/74.3/67.9/6.4,
      429/lagoon/{SFT+RL}/80.6/74.1/6.5}{
      \node[group] at (\xx,-10.5) {\model};
      \fill[\ink!29] ({\xx-14},0) rectangle ({\xx-.65},{.74*\baseval});
      \fill[\ink] ({\xx+.65},0) rectangle ({\xx+14},{.74*\proval});
      \node[score,anchor=north] at ({\xx-7.3},{.74*\baseval-2}) {\baseval};
      \ifdim\proval pt<5pt
        \node[score] at ({\xx+7.3},{.74*\proval+1.5}) {\proval};
        \def\tipgap{8.5}
      \else
        \node[score,anchor=north,text=white] at ({\xx+7.3},{.74*\proval-2}) {\proval};
        \def\tipgap{.65}
      \fi
      \draw[black!83,line width=.65pt,->,>=stealth] ({\xx-7.3},{.74*\baseval+.6}) -- ({\xx+7.3},{.74*\baseval+.6}) -- ({\xx+7.3},{.74*\proval+\tipgap});
      \node[delta] at (\xx,{.74*\baseval+2.1}) {\textminus\loss};}
  \end{tikzpicture}\par
  \caption{\textbf{Generalization after training on LIBERO.} \textbf{(a)} Lines show success rates on standard LIBERO, LIBERO-Plus (seven perturbations), and LIBERO-Pro (four perturbations, excluding unmodified trials). SFT and SFT+RL denote Datum-4B after supervised fine-tuning alone and after additional reinforcement learning, respectively. \textbf{(b)} The agent must achieve a new goal in the original layout. \textbf{(c)} The agent must achieve the original goal after two objects swap positions. In both panels, light bars show success rates on standard LIBERO and dark bars show success rates on the corresponding LIBERO-Pro test. The number above each arrow gives the change in percentage points. We evaluated both Datum agents on all three benchmarks and PEAR-27B's \href{https://huggingface.co/mit-han-lab/Qwen3.8-27B-PEAR-LIBERO_only}{public LIBERO-only checkpoint} on LIBERO-Plus and LIBERO-Pro. All other scores come from Tang et al.~\cite[Fig.~4]{pear}.}\label{fig:transfer}
  \end{figure}}

\newcommand{\datumrl}{%
  \begin{figure}[!t]
  \centering
  \definecolor{rlbase}{HTML}{71879B}
  \begin{tikzpicture}[x=1bp,y=1bp,font=\sffamily\fontsize{8.3}{9.6}\selectfont,
    every node/.style={inner sep=0pt,outer sep=0pt},
    paneltitle/.style={anchor=base west,font=\sffamily\bfseries\fontsize{9.5}{11}\selectfont},
    tick/.style={font=\sffamily\fontsize{7.7}{9}\selectfont,text=black!78},
    value/.style={font=\sffamily\bfseries\fontsize{7.8}{9}\selectfont},
    guide/.style={line width=.45pt,draw=black!15}]
    \node[anchor=west,font=\sffamily\bfseries\fontsize{8.5}{10}\selectfont] at (0,149) {Task success (\%)};
    \fill[rlbase] (319,145.5) rectangle (326,152.5);
    \node[anchor=west] at (330,149) {SFT only};
    \fill[lagoon] (384,145.5) rectangle (391,152.5);
    \node[anchor=west] at (395,149) {SFT+RL};
    \draw[black!20,line width=.5pt] (0,139) -- (442,139);
    \node[paneltitle] at (26,126) {\textcolor{lagoon}{a}\enspace LIBERO by suite};
    \node[paneltitle] at (209,126) {\textcolor{lagoon}{b}\enspace Turning on the stove};
    \node[paneltitle] at (333,126) {\textcolor{lagoon}{c}\enspace Other 38 tasks};
    \node[tick,anchor=base west] at (26,114) {40 RL updates, 500 trials per suite};
    \node[tick,anchor=base west] at (209,114) {20 RL updates, 20 trials};
    \node[tick,anchor=base west] at (333,114) {20 RL updates, 760 trials};
    \draw[black!17,line width=.5pt] (201,0) -- (201,134) (324,0) -- (324,134);
    \foreach \pct in {0,25,50,75,100}{%
      \pgfmathsetmacro{\yval}{23+.76*\pct}
      \draw[guide] (26,\yval) -- (196,\yval) (208,\yval) -- (318,\yval) (331,\yval) -- (442,\yval);
      \node[anchor=east,tick] at (22,\yval) {\pct\%};}
    \draw[black!42,line width=.5pt] (26,23) -- (196,23) (208,23) -- (318,23) (331,23) -- (442,23);
    \foreach \xmid/\beforeval/\afterval in {47/84.0/89.0,90/97.0/99.4,133/73.6/78.6,176/42.4/55.4,233/40.0/80.0,291/0.0/0.0,356/75.9/79.7,414/76.3/79.6}{%
      \fill[rlbase] ({\xmid-18},23) rectangle ({\xmid-1},{23+.76*\beforeval});
      \fill[lagoon] ({\xmid+1},23) rectangle ({\xmid+18},{23+.76*\afterval});
      \node[value,text=rlbase!80!black,anchor=south] at ({\xmid-9.5},{26+.76*\beforeval}) {\beforeval};
      \node[value,text=lagoon,anchor=south] at ({\xmid+9.5},{26+.76*\afterval}) {\afterval};}
    \foreach \xx/\suite in {47/Spatial,90/Object,133/Goal,176/LIBERO-10}{%
      \node[anchor=base] at (\xx,9) {\suite};}
    \foreach \xx/\condition in {233/With,291/Without,356/With,414/Without}{%
      \node[anchor=base] at (\xx,10) {\condition\ knob};
      \node[anchor=base] at (\xx,0) {examples};}
  \end{tikzpicture}\par
  \caption{\textbf{The effect of online RL on knob turning depended on prior demonstrations of that skill.} Bars show Datum-4B success rates after supervised fine-tuning (SFT) and after additional online reinforcement learning (SFT+RL). (a) We evaluated the same four LIBERO suites before and after 40 RL updates. (b, c) In a separate experiment, we included or removed knob-turning examples during SFT. Both agents could practice all 40 tasks during 20 RL updates. We tested both agents on the same held-out layouts. Panel (b) isolates turning on the stove. Panel (c) covers the 38 tasks that do not require turning the knob.}\label{fig:rl}
  \end{figure}}

\newcommand{\datumrlplus}{%
  \begin{inlinefigure}
  \begin{tikzpicture}[x=1bp,y=1bp,font=\sffamily\fontsize{8.2}{9.4}\selectfont,
    every node/.style={inner sep=0pt,outer sep=0pt},
    before/.style={fill=white,draw=black!72,line width=1.05pt},
    after/.style={fill=lagoon,draw=white,line width=.5pt}]
    \node[anchor=west,font=\sffamily\bfseries\fontsize{9}{10}\selectfont] at (0,78) {Successful trials out of 112 on LIBERO-Plus};
    \draw[before] (246,78) circle (2.5bp);
    \node[anchor=west] at (253,78) {SFT only};
    \draw[after] (338,78) circle (2.9bp);
    \node[anchor=west] at (345,78) {SFT + 40 RL updates};
    \draw[black!16,line width=.5pt] (221,0) -- (221,68);
    \foreach \offset in {0,229}{%
      \foreach \countval in {50,60,70,80,90,100}{%
        \pgfmathsetmacro{\gridx}{\offset+71+1.96*(\countval-50)}
        \draw[black!14,line width=.45pt] (\gridx,9) -- (\gridx,68);
        \node[anchor=base,text=black!75,font=\sffamily\fontsize{7.5}{9}\selectfont] at (\gridx,0) {\countval};}}
    \foreach \offset/\yrow/\condition/\valone/\valtwo in {0/62/Camera view/59/82,0/47/Lighting/71/83,0/32/Object layout/70/82,0/17/Robot initial state/81/91,229/62/Sensor noise/70/78,229/47/Background/82/89,229/32/Language/66/69}{%
      \pgfmathsetmacro{\startx}{\offset+71+1.96*(\valone-50)}
      \pgfmathsetmacro{\endx}{\offset+71+1.96*(\valtwo-50)}
      \node[anchor=west] at (\offset,\yrow) {\condition};
      \draw[black!45,line width=1.15pt] (\startx,\yrow) -- (\endx,\yrow);
      \draw[before] (\startx,\yrow) circle (2.45bp);
      \draw[after] (\endx,\yrow) circle (2.9bp);
      \node[anchor=east] at ({\offset+213},\yrow) {\valone\,$\rightarrow$\,\textcolor{lagoon}{\textbf{\valtwo}}};}
  \end{tikzpicture}\par
  \caption{\textbf{Success under seven types of perturbation in LIBERO-Plus.} Each line compares Datum-4B-SFT with the same agent after 40 online RL updates on 112 matched trials. The largest gain came from changes in camera viewpoint.}\label{fig:rl-plus}
  \end{inlinefigure}}

\newcommand{\datuminstructions}{%
  \begin{figure}[!h]
  \centering
  \definecolor{fixedrep}{HTML}{B75021}
  \begin{tikzpicture}[x=1bp,y=1bp,font=\sffamily\fontsize{8.3}{9.6}\selectfont,
    every node/.style={inner sep=0pt,outer sep=0pt},
    paneltitle/.style={anchor=base west,font=\sffamily\bfseries\fontsize{9.5}{11}\selectfont},
    tick/.style={font=\sffamily\fontsize{7.7}{9}\selectfont,text=black!78},
    value/.style={font=\sffamily\bfseries\fontsize{8.3}{9.5}\selectfont},
    guide/.style={line width=.45pt,draw=black!15}]
    \node[paneltitle] at (0,145) {\textcolor{lagoon}{a}\quad Success after SFT};
    \node[paneltitle] at (232,145) {\textcolor{lagoon}{b}\quad Generalization to reversed gripper commands};
    \draw[black!16,line width=.5pt] (222,0) -- (222,153);
    \fill[fixedrep] (6,126) rectangle (13,133);
    \node[anchor=west] at (18,129.5) {Fixed representation};
    \fill[lagoon] (108,126) rectangle (115,133);
    \node[anchor=west] at (120,129.5) {Varied representations};
    \draw[fixedrep,dashed,line width=1.2pt] (232,129.5) -- (247,129.5);
    \fill[fixedrep] (237,127) rectangle (242,132);
    \node[anchor=west] at (251,129.5) {Fixed representation};
    \draw[lagoon,line width=1.4pt] (334,129.5) -- (349,129.5);
    \fill[lagoon] (341.5,129.5) circle (2.7bp);
    \node[anchor=west] at (353,129.5) {Varied representations};
    \foreach \pct in {0,25,50,75,100}{%
      \pgfmathsetmacro{\yval}{24+.85*\pct}
      \draw[guide] (27,\yval) -- (213,\yval) (258,\yval) -- (441,\yval);
      \node[anchor=east,tick] at (22,\yval) {\pct\%};
      \node[anchor=east,tick] at (253,\yval) {\pct\%};}
    \draw[black!45,line width=.55pt] (27,24) -- (213,24) (258,24) -- (441,24);
    \foreach \xmid/\fixedval/\variedval in {55/73.1/74.4,116/11/86,180/1/94}{%
      \fill[fixedrep] ({\xmid-21},24) rectangle ({\xmid-1.5},{24+.85*\fixedval});
      \fill[lagoon] ({\xmid+1.5},24) rectangle ({\xmid+21},{24+.85*\variedval});
      \node[value,text=fixedrep,anchor=south] at ({\xmid-11.25},{27+.85*\fixedval}) {\fixedval};
      \node[value,text=lagoon,anchor=south] at ({\xmid+11.25},{27+.85*\variedval}) {\variedval};}
    \node[align=center,anchor=north] at (55,18) {Standard\\representation};
    \node[align=center,anchor=north] at (116,18) {Shifted\\origin};
    \node[align=center,anchor=north] at (180,18) {Reversed\\gripper commands};
    \begin{scope}[shift={(0,24)},y=.85bp]
      \draw[fixedrep,line width=1.4pt,dash pattern=on 3pt off 2pt] (264,61) -- (320,3) -- (376,1) -- (432,1);
      \draw[lagoon,line width=1.65pt] (264,54) -- (320,75) -- (376,86) -- (432,94);
      \foreach \xval/\fixedval/\variedval/\stage in {264/61/54/25,320/3/75/50,376/1/86/75,432/1/94/100}{%
        \draw[fill=fixedrep,draw=white,line width=.6pt] ({\xval-2.8},{\fixedval-3.3}) rectangle ({\xval+2.8},{\fixedval+3.3});
        \draw[fill=lagoon,draw=white,line width=.6pt] (\xval,\variedval) circle (3bp);
        \node[value,text=fixedrep,anchor=south] at (\xval,{\fixedval+6.5}) {\fixedval};
        \ifnum\stage=25\relax
          \node[value,text=lagoon,anchor=north] at (\xval,{\variedval-7}) {\variedval};
        \else
          \node[value,text=lagoon,anchor=south] at (\xval,{\variedval+6.5}) {\variedval};
        \fi
        \node[tick,anchor=north] at (\xval,-6) {\stage\%};}
    \end{scope}
    \node[anchor=base] at (349,0) {Fraction of SFT completed};
  \end{tikzpicture}\par
  \caption{\textbf{Varying how arm movements are encoded during training improves generalization to reversed gripper commands.} Both agents saw the same physical trajectories and used the same gripper commands throughout supervised fine-tuning (SFT). Only Datum-4B-SFT saw multiple action representations for the arm. (a) We report task success on 800 standard LIBERO trials and 100 trials each with a shifted origin or reversed gripper commands. The system prompt described each change. (b) At four SFT checkpoints, we evaluated both agents on the same 100 trials with the gripper commands reversed. Neither agent had seen this reversal during training.}\label{fig:instructions}
  \end{figure}}

\newcommand{\datumworkedexample}{%
  \begin{inlinefigure}
  \begin{tikzpicture}[x=1bp,y=1bp,font=\sffamily\fontsize{8.5}{10}\selectfont,
    every node/.style={inner sep=0pt,outer sep=0pt},
    ruleonly/.style={fill=white,draw=black!72,line width=1.2pt},
    example/.style={fill=lagoon,draw=white,line width=.65pt},
    value/.style={font=\sffamily\bfseries\fontsize{8.5}{10}\selectfont}]
    \node[anchor=west,font=\sffamily\bfseries\fontsize{9}{10}\selectfont] at (0,65) {Successful trials out of 100};
    \draw[ruleonly] (238,65) circle (2.65bp);
    \node[anchor=west] at (246,65) {Rule only};
    \draw[example] (322,65) circle (3.2bp);
    \node[anchor=west] at (330,65) {Rule + one worked example};
    \foreach \pct in {0,25,50,75,100}{%
      \draw[black!15,line width=.5pt] ({109+3.18*\pct},9) -- ({109+3.18*\pct},54);
      \node[text=black!75,anchor=base] at ({109+3.18*\pct},0) {\pct};}
    \node[anchor=west] at (0,42) {Gripper threshold};
    \node[anchor=west] at (0,20) {Tool-frame axes};
    \foreach \yrow/\alone/\shown in {42/1/95,20/75/54}{%
      \pgfmathsetmacro{\startx}{109+3.18*\alone}
      \pgfmathsetmacro{\endx}{109+3.18*\shown}
      \draw[black!40,line width=1.2pt] (\startx,\yrow) -- (\endx,\yrow);
      \draw[ruleonly] (\startx,\yrow) circle (2.9bp);
      \draw[example] (\endx,\yrow) circle (3.55bp);
      \ifnum\alone<\shown\relax
        \node[anchor=east,value,text=black!76] at ({\startx-6},\yrow) {\alone};
        \node[anchor=west,value,text=lagoon] at ({\endx+6},\yrow) {\shown};
      \else
        \node[anchor=west,value,text=black!76] at ({\startx+6},\yrow) {\alone};
        \node[anchor=east,value,text=lagoon] at ({\endx-6},\yrow) {\shown};
      \fi}
  \end{tikzpicture}\par
  \caption{\textbf{Effect of adding a worked example to the system prompt.} We kept Datum-4B-SFT+RL fixed and repeated the same 100 LIBERO trials with and without an example. The example helped when closing the gripper required a value of $-5$ or below but reduced success when the axes rotated with the wrist.}\label{fig:worked-example}
  \end{inlinefigure}}

\begin{document}
\raggedbottom
\clubpenalties 2 10000 0\relax
\widowpenalty=10000
\emergencystretch=1.4em
\thispagestyle{plain}
\enlargethispage{19pt}
\begingroup
\setlength{\parskip}{0pt}
\setlength{\figuretextsep}{0pt}
\centering
\vspace*{-8pt}
\hrule height 1.6pt
\vspace{9pt}
{\fontsize{22}{26}\selectfont\bfseries Datum: A Simple yet Surprisingly Strong\\[2pt]
Baseline for Native Robot-Use Agents\par}
\vspace{9pt}
\hrule height .65pt
\vspace{7pt}
{\fontsize{11.6}{12.75}\selectfont\authorline\par}
\vspace{4pt}
{\fontsize{9.65}{11.1}\selectfont\affiliationline\par}
\vspace{4pt}
{\small\contactline\par}
\vspace{1.5pt}
{\small
  \linkicon{\faGithub}\, GitHub\enspace\href{\codeurl}{\texttt{\codeurl}}\\[1pt]
  \linkicon{\textcolor{lagoon}{\faGlobe}}\, Project Page\enspace\href{\projecturl}{\texttt{\projecturl}}\par}
\vspace{7pt}
{\large\bfseries\scshape Abstract\par}
\vspace{6pt}
\begin{minipage}{.99\linewidth}
\fontsize{10.3}{11.9}\selectfont\hyphenpenalty=3000
We study how to post-train open-weight vision--language models as native robot-use agents (RUAs) that generate text commands directly from images, robot state, and instructions. PEAR trained a 27B vision--language model using online reinforcement learning (RL) in simulation and demonstrated zero-shot transfer to real robots. However, when we applied the same approach to Qwen3.5-4B on LIBERO, the model succeeded in only 4 of 1,952 attempts, too few for a single policy update. To address this cold-start problem, we introduce \textbf{Datum}, a simple approach to supervised fine-tuning (SFT) that requires neither human demonstrations nor a stronger teacher model. Datum uses simulator state to generate scripted demonstrations that provide supervision for both reasoning and actions. We augment these demonstrations to help the agent generalize across action representations and recover from execution errors. Surprisingly, \textbf{SFT alone} enabled Datum-4B to match PEAR-27B on LIBERO (74.3\% vs.\ 74.4\% success) using about \textbf{1/880} of PEAR's estimated training compute on this benchmark. Datum-4B also transferred zero-shot to a real robot while largely retaining its general capabilities. Further online RL raised LIBERO success to 80.6\%, with the largest gains on multi-stage tasks that combined familiar skills. Our findings suggest that online RL can improve the reliability of skills learned from demonstrations, while acquiring new skills from task rewards alone remains challenging.

\end{minipage}\par
\vspace{6pt}
\datumoverview
\endgroup

\fontsize{9.9}{11.9}\selectfont
\section{Introduction}
\label{sec:intro}

Recent advances in vision--language models (VLMs) have enabled robot-use agents (RUAs) to perform manipulation tasks on real robots~\cite{menon2026astra,efe2026realrobot}. We focus on \emph{native robot-use agents}, which generate text commands directly from camera images, robot state, and natural language instructions~\cite{pear,liu2026phycoder,zhang2026spar}. Without external tools for perception or motion planning, the VLM must locate objects, reason about their spatial relationships, and translate its decisions into precise robot commands. While frontier VLMs have shown promising results, open-weight VLMs often struggle to perform these tasks reliably without robot-specific training~\cite{pear}. \emph{How can we efficiently post-train open-weight VLMs for native robot control?}

PEAR~\cite{pear} showed that online reinforcement learning (RL) in simulation can enable zero-shot transfer to a real robot, but learning from a binary task reward required extensive trial and error. After training only in LIBERO~\cite{libero} and RoboDojo~\cite{chen2026robodojo}, its 27B open-weight VLM completed 18 of 30 trials on a previously unseen dual-arm robot. The full PEAR run consumed about 50,000 H100-equivalent GPU-hours. When we applied the same approach to Qwen3.5-4B~\cite{qwen} on LIBERO, the model succeeded in just 4 of 1,952 attempts, too few for even the first policy update within our budget (Appendix~\ref{app:probe}).

Supervised fine-tuning (SFT) can address this cold-start problem by giving the model a target action at each step, even before it can complete a task on its own. The challenge is to obtain this supervision at low cost. Collecting human demonstrations for each new task takes time~\cite{libero,zhang2026turborua}. Distilling successful trajectories from a stronger model~\cite{neso,zhang2026turborua} requires a teacher that can already perform the task. Could the simulator itself generate the demonstrations needed for SFT?

We introduce \textbf{Datum}, a simple SFT approach for native robot control that requires neither human demonstrations nor distillation from a stronger model (Figure~\ref{fig:overview}a). The key idea is to use the simulator state to generate supervision for \emph{both reasoning and actions}. At each step, a task-specific script selects the next physical movement. For example, when approaching a box, the script uses the positions of the gripper and the box to compute how far the gripper should move to stop just above the grasp point. It fills in a reasoning template with these measurements to explain the calculation and encodes the movement as a text command. We train the VLM to generate both the explanation and the command from the camera images, robot state, and instructions available to the agent.

These scripts provide supervision at every step, but repeated runs may expose the model to only a narrow range of situations. We use two forms of data augmentation in simulation to broaden this coverage (Figure~\ref{fig:supervision}). For each variation, the script generates the corresponding reasoning and commands. First, a model trained in a single coordinate frame may learn a fixed mapping from images to commands that fails when the axes rotate. We therefore encode the same physical trajectory using different action representations and adjust both the reasoning and the commands accordingly. Second, successful demonstrations rarely show how to recover from mistakes. We perturb scripted actions to induce errors such as missed grasps. The script then uses the resulting simulator state to explain what went wrong and generate a corrective command. To help preserve the VLM's general capabilities during SFT~\cite{pear}, we also include \emph{replay} examples~\cite{huang2024rehearsal} that pair general questions with the pretrained model's own answers.

Our initial goal with Datum was to give the agent a better starting point for online RL. To our surprise, Qwen3.5-4B matched PEAR-27B on LIBERO with SFT alone. This result led us to ask whether online RL could teach the agent skills not covered by the demonstrations or would mainly help it perform familiar skills more reliably.

Our main contributions are as follows.
\begin{itemize}
    \setlength{\itemsep}{2pt}
    \setlength{\parsep}{0pt}
    \item We introduce \textbf{Datum}, a simple method for training open-weight VLMs as native robot-use agents without human demonstrations or a stronger teacher model. Scripts use the simulator state to generate supervision for both reasoning and actions. We augment these demonstrations to help the agent generalize across action representations and recover from execution errors.
    \item With \textbf{SFT alone}, Datum-4B matches PEAR-27B on LIBERO (74.3\% vs.\ 74.4\% success) using about \textbf{1/880} of PEAR's estimated training compute on this benchmark (Figure~\ref{fig:overview}). The agent also transfers zero-shot to a real robot and largely retains the base model's performance on general benchmarks.
    \item Further \textbf{online RL} raises Datum-4B's success rate on LIBERO from 74.3\% to 80.6\%, with the largest gains on multi-stage tasks that combine familiar skills. Our findings suggest that online RL is more effective at refining skills learned from demonstrations than at teaching new skills from task rewards alone (Section~\ref{sec:outcome}).
\end{itemize}
\section{Related work}
\label{sec:related}

\subsection{Robot-use agents}

Research on robot-use agents has followed two main directions. One focuses on \emph{harness design} while keeping the model weights fixed. This approach applies to both proprietary models~\cite{chu2026openrua} and open-weight models~\cite{yang2026ora}. For example, JustRUA~\cite{wang2026justrua} studies how visual history and scene geometry affect GPT-6 Astra's performance.

The other focuses on \emph{post-training open-weight VLMs} to write control programs or issue commands directly (Table~\ref{tab:rua}). Following Code as Policies~\cite{liang2023code}, Fast-RUA~\cite{guo2026fastrua} and CaPtain~\cite{fan2026captain} use Python to call perception tools. EmbodyAgent~\cite{dai2026embodyagent} uses Python with access only to observations and low-level commands.

\begin{table}[!t]
\caption{\textbf{Post-training for open-weight RUAs.} Auxiliary tools exclude basic robot interfaces and controllers. A dash means no SFT. Arrows show the training order. $^{*}$These agents also use their own successful trajectories for SFT.}
\label{tab:rua}
\centering
{\fontsize{9}{10.5}\selectfont
\setlength{\tabcolsep}{2.5pt}
\newcommand{\sftthenrl}{SFT\,$\rightarrow$\,RL}
\begin{tabular*}{\linewidth}{@{}l@{\extracolsep{\fill}}lllc@{}}
\toprule
\textbf{Agent} & \textbf{Output} & \textbf{Auxiliary tools} & \textbf{Source of SFT demonstrations} & \textbf{Post-training} \\
\midrule
Fast-RUA-27B~\cite{guo2026fastrua} & Python code & 3D perception & Teacher model (GPT-6 Astra) & \sftthenrl \\
CaPtain-4B~\cite{fan2026captain} & Python code & Perception, motion & Teacher models (Astra and Sol)$^{*}$ & \sftthenrl \\
EmbodyAgent-9B~\cite{dai2026embodyagent} & Python code & None & Teacher model (GPT-6 Astra) & \sftthenrl \\
Unified-RUA-4B~\cite{zhan2026unifiedrua} & Trajectory segment & Optional queries & Existing robot datasets & SFT \\
\midrule
Phycoder-27B~\cite{liu2026phycoder} & Waypoints in text & None & --- & RL \\
PEAR-27B~\cite{pear} & Pose in text & None & --- & RL \\
Neso-27B~\cite{neso} & Pose in text & None & --- & RL \\
Neso-4B~\cite{neso} & Pose in text & None & Teacher model (Neso-27B) & \sftthenrl \\
TurboRUA-4B~\cite{zhang2026turborua} & Pose in text & None & Humans and teacher models$^{*}$ & \sftthenrl \\
\midrule
\textbf{Datum-4B-SFT} & Pose in text & None & \textcolor{lagoon}{\textbf{Scripts in simulation}} & SFT \\
\textbf{Datum-4B-SFT+RL} & Pose in text & None & \textcolor{lagoon}{\textbf{Scripts in simulation}} & \sftthenrl \\
\bottomrule
\end{tabular*}}
\end{table}

We focus on \emph{native robot control}, where the VLM learns to issue text commands directly from visual observations~\cite{liu2026phycoder,zhang2026spar}. PEAR~\cite{pear} and Neso-27B~\cite{neso} use RL alone. Neso-4B~\cite{neso} starts with SFT on Neso-27B rollouts, while TurboRUA~\cite{zhang2026turborua} combines human demonstrations with policy rollouts. In Datum, simulator scripts supply both the reasoning and the actions used for SFT.

\subsection{Generating and augmenting robot demonstrations}

Simulation makes it possible to generate robot demonstrations at scale. RLBench~\cite{james2020rlbench} plans paths between waypoints, while SimVLA~\cite{baik2026simvla} composes skills into trajectories for pretraining. SynthDemo-RL~\cite{kingetsu2026synthdemo} uses simulated demonstrations to help a policy learn from sparse rewards. In Datum, scripts use the same simulator measurements to select each movement and explain that choice.

One way to diversify demonstrations is to vary how actions are represented. While LIBERO-Pro~\cite{pro} and LIBERO-CF~\cite{fang2026vision} study changes to task instructions, we keep the task fixed and vary how the same movement is encoded. A related study in Sokoban found that varying action names during SFT improved generalization to new mappings~\cite{lin}.

A second approach is to include states the robot may reach after an error. DAgger~\cite{ross2011dagger} queries an expert in states the learner visits, and SimPT~\cite{wang2026simpt} generates corrections from failed rollouts. DART~\cite{laskey2017dart}, RePO-VLA~\cite{liufu2026repovla}, and ARSTAG~\cite{li2026arstag} introduce perturbations during data collection. Datum perturbs scripted actions and keeps a correction only if the script completes the task from the perturbed state.

\subsection{The roles of SFT and online RL in agent training}

Agent training often combines SFT on demonstrations with online RL. For computer-use agents, ProCUA-SFT~\cite{jung2026procuasft} derives step-level supervision from synthetic trajectories, and NorthCUA~\cite{zhang2026northcua} follows SFT with RL. OpenWebRL~\cite{yang2026openwebrl} finds that agents initialized with SFT outperform those initialized from the base model throughout RL. We study how well SFT alone prepares an agent for native robot control.

Higher success rates alone do not reveal what an agent learns during RL. MolmoWeb2~\cite{sushko2026molmoweb2} reports that web agents backtrack more often and repeat fewer actions after RL. Studies of RL with verifiable rewards ask whether language models acquire new reasoning strategies or use familiar ones more often~\cite{yue2025does,liu2025prorl}. We ask whether online RL helps robots execute familiar skills more reliably and whether it can also teach new ones.

\section{Datum}
\label{sec:supervision}

We first describe how a native robot-use agent issues commands (Section~\ref{sec:native}). Figure~\ref{fig:supervision} shows how we generate reasoning and actions in simulation, vary the action representation, and add recovery examples (Sections~\ref{sec:scripted-actions}--\ref{sec:recovery}). We then mix these demonstrations with general question--answer pairs for SFT (Section~\ref{sec:training}).

\subsection{Native robot control}
\label{sec:native}

In native robot control, a vision--language model (VLM) issues text commands in response to visual feedback. In Figure~\ref{fig:interaction}, the VLM directs the robot to realign the open gripper after a missed grasp. The next camera images show whether the fingers are in position to close around the box.

\datuminteraction

The system prompt describes the action representation $r$, which determines how a physical movement is encoded as a command. For example, a controller may expect an absolute target position or a displacement from the current gripper position. We denote this description, including the coordinate frame and units, by $c_r$. The task instruction $g$ specifies the goal.

At step $t$, the VLM uses $c_r$, $g$, and the current observation $o_t$ to generate a text command $y_t$. The observation may include camera images and robot state. Some agents also use past observations and commands~\cite{pear}. The controller interprets $y_t$ according to $r$ and executes the physical action $a_t$.
\[
  (c_r, g, o_t) \xrightarrow{\mathrm{VLM}} y_t \xrightarrow{\mathrm{Controller}} a_t .
\]
\subsection{Generating reasoning and actions from simulator states}
\label{sec:scripted-actions}

Datum uses task-specific scripts to choose and explain each movement in a demonstration. We obtain the initial state $s_0$ by randomizing object layouts in LIBERO and excluding those that match or closely resemble an evaluation layout (Appendix~\ref{app:skills-layouts}). At step $t$, the script for task $g$ uses object poses and contacts in the simulator state $s_t$ to select a physical action $a_t^\star=f_g(s_t)$. The simulator executes this action to produce the next state $s_{t+1}$.

For each step of a demonstration, we construct an SFT target that explains how the robot should move and provides the corresponding text command. The observation $o_t$ includes only the external and wrist camera images, the gripper pose $p_t^r$ in the frame specified by $r$, and the distance between the fingers. To explain the movement, the script inserts simulator measurements into a template written for that phase of the task. It then encodes $a_t^\star$ as the command $y_t^\star=\mathrm{Enc}_r(a_t^\star,p_t^r)$.

In Figure~\ref{fig:supervision}a, the offset from the gripper to the grasp point on the pudding box is $(9.8,-1.6,-23.3)$\,cm. The script fills in the template with this offset and the goal of stopping 12\,cm above the grasp point. This gives $\Delta z=12-23.3=-11.3$\,cm, so the command specifies a displacement of $(9.8,-1.6,-11.3)$\,cm.

\datumsupervision

\subsection{Varying the action representation}
\label{sec:conventions}

Our first augmentation varies the action representation to help the VLM learn which physical movement a task requires. A fixed representation lets the VLM map images directly to commands~\cite{lin}. For example, the VLM may always issue a $+y$ command to move left in the external camera view. After a $90^\circ$ rotation of the axes, the same movement requires a $+x$ command.

We keep the images and physical action $a_t^\star$ fixed while varying the origin, axis directions, angle units, field names, and choice of absolute or relative commands (see Appendix~\ref{app:representation-sampling} for sampling details). We update $c_r$, $p_t^r$, and $y_t^\star$ accordingly. Distances remain in centimeters, and the signs of the gripper commands stay fixed.

The script keeps the original reasoning and adds an explanation of the conversion, quoting the relevant instruction when needed. In Figure~\ref{fig:supervision}b, rotating the axes by $90^\circ$ changes the horizontal command from $(9.8,-1.6)$ to $(-1.6,-9.8)$\,cm. The vertical displacement stays the same.

We also rephrase $c_r$ to help the VLM recognize equivalent instructions. For example, asking for the displacement or the change in position leaves both $r$ and $y_t^\star$ unchanged.

\subsection{Generating recovery examples}
\label{sec:recovery}

When the VLM controls the robot, small errors can lead to states that rarely occur in scripted demonstrations~\cite{ross2011dagger}. Our second augmentation shows the VLM how to recover from such errors.

Inspired by DART~\cite{laskey2017dart}, we perturb scripted actions during data collection. We add small random errors or deliberately close the gripper early, interrupt a lift, or put an object back down. The simulator executes the perturbed action $\tilde a_t$, and the script selects a correction $a_{t+1}^\star=f_g(s_{t+1})$ from the resulting state $s_{t+1}$.

We construct each recovery example by pairing the observation after the error, $o_{t+1}$, with the script's explanation of what went wrong and the corresponding corrective command. In Figure~\ref{fig:supervision}c, the fingers close 3\,cm off target. The script explains that the gripper is empty and directs it to reopen and rise 5\,cm.

We test each correction by letting the script continue from $s_{t+1}$ with all perturbations disabled. We keep the example only if the robot completes the task, here by grasping the pudding box and placing it in the basket.

\subsection{Supervised fine-tuning with replay}
\label{sec:training}

Fine-tuning exclusively on robot demonstrations may weaken the VLM's general language and vision--language capabilities. To help preserve these capabilities, we mix robot demonstrations with general question--answer pairs during SFT, a form of \emph{replay}~\cite{huang2024rehearsal}. We first screen text-only and image-based questions for overlap with the evaluation benchmarks (Appendix~\ref{app:replay-data}). We use the pretrained VLM itself to answer the remaining questions so that the targets reflect how it responded before robot training.

We fine-tune Qwen3.5-4B on a mixture of 70\% robot examples and 30\% replay examples (Table~\ref{tab:mixture}). For robot examples, we compute the loss over both the scripted reasoning and the final text command. For replay examples, we compute the loss over the pretrained VLM's response. We apply LoRA~\cite{hu2022lora} to both the vision encoder and the language model.
\section{Experiments}
\label{sec:results}

We study what a 4B VLM can learn from scripted demonstrations and what it gains from subsequent online RL. After describing our setup (Section~\ref{sec:experimental-setup}), we compare task success, training cost, and inference cost for Datum and PEAR on LIBERO and test whether Datum transfers to a real robot (Section~\ref{sec:main-results}). We then isolate the effects of the two data augmentations and replay (Section~\ref{sec:promptable}). Finally, we test whether RL helps the agent improve existing skills and learn a new one without demonstrations (Section~\ref{sec:outcome}).

\subsection{Experimental Setup}
\label{sec:experimental-setup}

\textbf{Training.} We train Datum-4B on 40 LIBERO tasks~\cite{libero}, 10 each from Spatial, Object, Goal, and LIBERO-10. After excluding near-duplicates of evaluation layouts, we use six scripted skills to generate demonstrations across 2,543 layouts (Appendix~\ref{app:skills-layouts}). We fine-tune Qwen3.5-4B~\cite{qwen} for 13,383 steps on the mixture in Section~\ref{sec:training} to obtain Datum-4B-SFT. We then apply 40 updates of group relative policy optimization~\cite{grpo} with a binary reward for task completion to obtain Datum-4B-SFT+RL (Appendix~\ref{app:cost}).

\textbf{Baselines.} Our main baseline is PEAR-27B~\cite{pear}, which learns robot control through online RL without demonstrations. For a fair comparison, we use its \emph{LIBERO-only} checkpoint so that both methods train on the same 40 robot tasks. We also compare with GPT-6.1 Sol and GPT-6 Astra at two levels of reasoning effort and with $\pi_{0.5}$, a vision--language--action (VLA) model fine-tuned on LIBERO.

\textbf{Evaluation.} On standard LIBERO, we evaluate both Datum agents on 2,000 episodes (50 initial states per task) using PEAR's code and sampling at temperature~1.0. We use the baseline scores reported by Tang et al.~\cite[Table~2]{pear}. Since online RL samples from these initial states, we test held-out layouts separately (Section~\ref{sec:outcome}).

To assess generalization, we evaluate PEAR-27B and both Datum agents on two additional benchmarks (Appendix~\ref{app:robustness}). LIBERO-Plus~\cite{plus} varies conditions such as viewpoint and lighting, while LIBERO-Pro~\cite{pro} changes the task, object positions, instruction wording, or object appearance.

\subsection{Performance, Efficiency, and Generalization}
\label{sec:main-results}

\begin{table}[!t]
\centering
\caption{\textbf{Task success, training cost, and inference cost on LIBERO.} We average success rates across four suites. Medium and max denote GPT reasoning effort. Training costs are cumulative H100-equivalent GPU-hours, with fractions relative to PEAR-27B's estimated training cost. Inference cost is the mean GPU time per episode. Baseline success rates come from Tang et al.~\cite[Table~2]{pear}.}
\label{tab:standard}
{\small\renewcommand{\arraystretch}{1.06}
\setlength{\tabcolsep}{0pt}
\definecolor{datumSftBar}{HTML}{3068A7}
\definecolor{refBar}{HTML}{84909E}
\newcommand{\liberoscore}[2]{%
  \makebox[2em][r]{#1}\hspace{.85em}%
  \tikz[baseline=-.31ex,x=.79bp,y=1bp]{%
    \fill[black!7] (0,0) rectangle (100,4.7);
    \fill[#2] (0,0) rectangle (#1,4.7);}}
\newcommand{\liberocost}[2]{\makebox[4.2em][r]{#1}\hspace{.65em}\makebox[3.5em][l]{#2}}
\begin{tabular}{@{}llcc@{}}
\toprule
\makebox[.25\linewidth][l]{\textbf{Agent}} & \makebox[.258\linewidth][l]{\textbf{Success (\%)}} & \makebox[.222\linewidth]{\textbf{Training cost} (GPU-h)} & \makebox[.27\linewidth]{\textbf{Inference cost} (GPU-s/episode)} \\
\midrule
$\pi_{0.5}$ (VLA) & \liberoscore{96.9}{refBar} & --- & --- \\
\addlinespace[2pt]
GPT-6.1 Sol (medium) & \liberoscore{48.1}{refBar} & --- & --- \\
GPT-6.1 Sol (max) & \liberoscore{76.2}{refBar} & --- & --- \\
\addlinespace[2pt]
GPT-6 Astra (medium) & \liberoscore{49.3}{refBar} & --- & --- \\
GPT-6 Astra (max) & \liberoscore{80.6}{refBar} & --- & --- \\
\midrule
PEAR-27B (RL) & \liberoscore{74.4}{refBar} & \liberocost{$\approx$33,000}{(ref.)} & 948 \\
\textbf{Datum-4B-SFT} & \liberoscore{74.3}{datumSftBar} & \liberocost{37.5}{\textbf{(1/880)}} & 86 \\
\textbf{Datum-4B-SFT+RL} & \liberoscore{80.6}{lagoon} & \liberocost{130.1}{\textbf{(1/254)}} & 84 \\
\bottomrule
\end{tabular}}
\end{table}

\textbf{Performance and efficiency.} We compared PEAR-27B with Datum-4B before and after online RL in terms of LIBERO success rate, total GPU time for training, and mean GPU time per episode (Table~\ref{tab:standard}). Datum-4B-SFT achieved 74.3\% success, compared with 74.4\% for PEAR-27B. Our scripts generated the demonstrations in about 415 CPU core-hours. Generating replay responses and fine-tuning the model took 37.5 H100-equivalent GPU-hours, about \textbf{1/880} of PEAR-27B's estimated training cost (Appendix~\ref{app:cost}). Datum-4B-SFT also used 91\% less GPU time per episode (86 vs.\ 948 GPU-seconds). After 40 online RL updates, success rose by 6.3 percentage points to 80.6\%, matching GPT-6 Astra at maximum reasoning effort (Table~\ref{tab:libero-suites}). With the same additional training budget, 10 RL updates yielded 1,555 successes in 2,000 trials, compared with 1,529 for continued SFT on the original demonstrations (Appendix~\ref{app:cost}, Table~\ref{tab:matched}).

\datumtransfer

\smallskip\textbf{Generalization in simulation.} Since our scripts cover all 40 tasks, we use LIBERO-Plus and LIBERO-Pro to test how well Datum adapts to changes in familiar scenes. Each Datum agent outperformed PEAR-27B on both benchmarks (Figure~\ref{fig:transfer}a). Relative to standard LIBERO, changing the goal or swapping two objects in LIBERO-Pro reduced success by 9.1 and 6.4 percentage points for Datum-4B-SFT and by 96.2 and 76.1 for $\pi_{0.5}$ (Figure~\ref{fig:transfer}b--c). 

\smallskip\textbf{Zero-shot transfer to a real robot.}\label{sec:physical} We tested whether skills learned with a simulated Franka transfer to a real arm of a different design without further training. In \emph{Pick-and-Place}, the robot had to place a named object in a basket (Figure~\ref{fig:real}a). The pretrained model failed all 20 trials, whereas each Datum agent succeeded in \textbf{15 of 20 trials}. SFT alone was therefore sufficient for zero-shot transfer on this task.

We used \emph{Color-Matched Pick-and-Place} to test whether the agents could match a block to a basket without being told the target color (Figure~\ref{fig:real}b). In all three conditions, the robot had to place the yellow block in the yellow basket. When the instruction named the yellow block or the yellow basket, the robot had to find the other object by color. Both Datum agents succeeded in all five trials per instruction. In the \emph{Neither} condition, the agents had to infer the target color by finding the only matching pair among four blocks and two baskets. Datum-4B-SFT succeeded in 2 of 10 trials and Datum-4B-SFT+RL in 4 of 10 (Appendix~\ref{app:physical}).

In the \emph{Neither} condition, both agents occasionally placed the purple block in the pink basket. We observed this error once with Datum-4B-SFT and three times with Datum-4B-SFT+RL. The similarity between the two colors may have contributed to these errors.

\begin{inlinefigure}
\begin{tikzpicture}[x=1bp,y=1bp,font=\sffamily\fontsize{8.35}{9.6}\selectfont,
 every node/.style={inner sep=0pt,outer sep=0pt},
 subhead/.style={anchor=base west,font=\sffamily\fontsize{9.1}{10.4}\selectfont\bfseries},
 cue/.style={anchor=base west,font=\fontsize{8.55}{10}\selectfont\itshape},
 rowname/.style={anchor=base west}, count/.style={anchor=base east},
 cols/.style={font=\sffamily\fontsize{8.0}{9.3}\selectfont\bfseries,text=black!80}]
 \begin{scope}[yshift=70bp]
 \node[subhead] at (0,56) {\textcolor{lagoon}{a}\quad Pick-and-Place};
 \node[cue] at (208,56) {“Pick up the bowl and place it in the basket.”};
 \node[rowname,cols] at (0,41) {Agent};
 \node[count,cols] at (198,41) {Successes / trials};
 \draw[black!36,line width=.48pt] (0,37) -- (198,37);
 \foreach \yy/\modname/\num in {26/{Qwen3.5-4B (Base)}/0,14/Datum-4B-SFT/15,2/Datum-4B-SFT+RL/15}{
   \node[rowname] at (0,\yy) {\modname};
   \node[count] at (198,\yy) {\num/20};}
 \foreach \xx/\stamp in {208/20839,267.5/20848,327/20889,386.5/20909}{
   \node[anchor=south west] at (\xx,0) {\includegraphics[width=57.5bp,trim=275bp 254bp 54bp 30bp,clip]{figures/real/bowl-\stamp.png}};}
 \end{scope}
 \draw[black!22,line width=.45pt] (0,66.5) -- (444,66.5);
 \node[subhead] at (0,56) {\textcolor{lagoon}{b}\quad Color-Matched Pick-and-Place};
 \node[cue] at (208,56) {The instruction names the yellow block in this example.};
 \node[rowname,cols] at (0,41) {Target named};
 \node[rowname,cols] at (60,41) {Agent selects};
 \node[count,cols] at (140,41) {Base};
 \node[count,cols] at (163,41) {SFT};
 \node[count,cols] at (198,41) {SFT+RL};
 \draw[black!36,line width=.48pt] (0,37) -- (198,37);
 \foreach \yy/\spec/\choice/\bases/\sfts/\rls in {26/{Yellow block}/{Matching basket}/{0/5}/{5/5}/{5/5},14/{Yellow basket}/{Matching block}/{0/5}/{5/5}/{5/5},2/Neither/{Matching pair}/{0/10}/{2/10}/{4/10}}{
   \node[rowname] at (0,\yy) {\spec};
   \node[rowname] at (60,\yy) {\choice};
   \node[count] at (140,\yy) {\bases};
   \node[count] at (163,\yy) {\sfts};
   \node[count] at (198,\yy) {\rls};}
 \newcommand{\colorframe}[3]{\node[anchor=south west] at (#1,0) {%
   \includegraphics[width=57.5bp,trim=#3,clip]{figures/real/color-sft-#2.png}};}
 \colorframe{208}{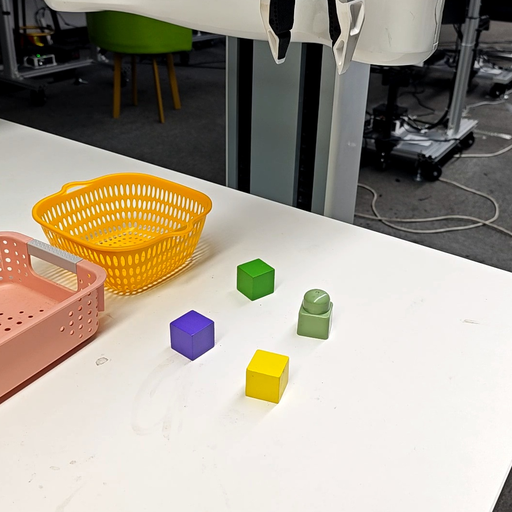}{0bp 74bp 108bp 146bp}
 \colorframe{267.5}{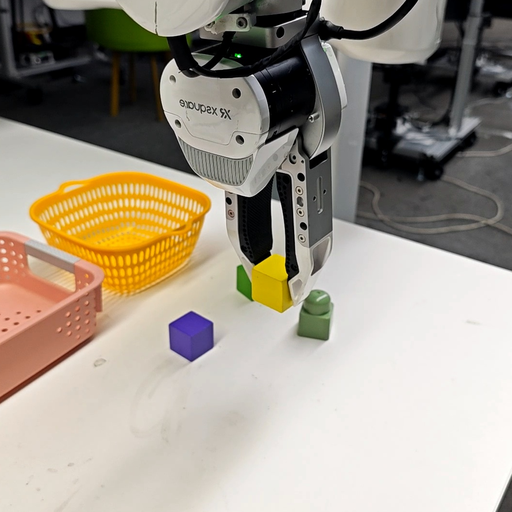}{0bp 89bp 108bp 131bp}
 \colorframe{327}{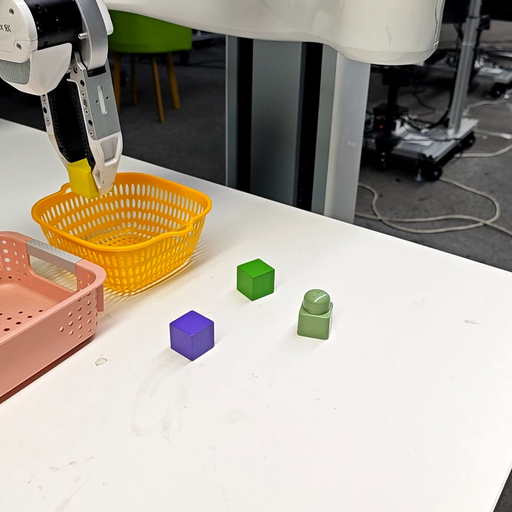}{0bp 154bp 108bp 66bp}
 \colorframe{386.5}{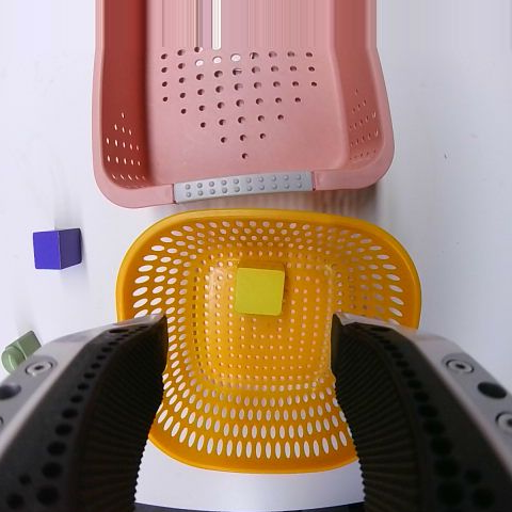}{75bp 96bp 33bp 124bp}
\end{tikzpicture}
\caption{\textbf{Zero-shot transfer to a real robot.} We report successes over total trials for Qwen3.5-4B (Base), Datum-4B-SFT (SFT), and Datum-4B-SFT+RL (SFT+RL). (a) In \emph{Pick-and-Place}, the robot must place a named object in a basket. (b) In \emph{Color-Matched Pick-and-Place}, all three conditions require placing the yellow block in the yellow basket within 40 steps. The instruction names one target or asks the robot to find the only matching pair without naming a color (\emph{Neither}). Each scene contains four blocks and a yellow basket. The \emph{Yellow block} and \emph{Neither} conditions also include a pink basket. Both image sequences show Datum-4B-SFT.}
\label{fig:real}
\end{inlinefigure}

\looseness=-1\relax\textbf{Preservation of general capabilities.} To assess whether training for robot control affected other abilities, we evaluated the pretrained model and both Datum agents on four general benchmarks (Table~\ref{tab:retention}, Appendix~\ref{app:general}). Mean accuracy stayed close to the pretrained model's score after SFT (69.5\% vs.\ 70.4\%) and fell to 67.9\% after online RL.
\par\smallskip\noindent\begin{minipage}{\linewidth}
\captionsetup{type=table,skip=5pt}
\centering
\caption{\textbf{Accuracy (\%) on general benchmarks.} We compare the pretrained \mbox{Qwen3.5-4B} model (Base), \mbox{Datum-4B-SFT}, and \mbox{Datum-4B-SFT+RL}.}
\label{tab:retention}
{\small\renewcommand{\arraystretch}{1.0}
\setlength{\tabcolsep}{3pt}
\begin{tabular*}{\linewidth}{@{}l@{\extracolsep{\fill}}ccccc@{}}
\toprule
Model & ERQA~\cite{deepmind2025erqa} & GPQA Diamond~\cite{rein2023gpqa} & MMMU~\cite{yue2024mmmu} & RealWorldQA~\cite{xai2024realworldqa} & \textbf{Mean} \\
\midrule
Qwen3.5-4B (Base) & 50.0 & 77.4 & 73.2 & 81.0 & \textbf{70.4} \\
Datum-4B-SFT & 48.8 & 76.5 & 71.7 & 81.0 & \textbf{69.5} \\
Datum-4B-SFT+RL & 46.5 & 78.2 & 71.0 & 76.0 & \textbf{67.9} \\
\bottomrule
\end{tabular*}}
\end{minipage}\par

\subsection{Analysis of SFT Data Design}
\label{sec:promptable}

To understand how the design of Datum's SFT data contributed to the results in Section~\ref{sec:main-results}, we conducted three ablation studies. We first tested whether varying the action representation helps the agent adapt to new ways of specifying the same physical movement. We then examined whether recovery examples help the agent correct execution errors and whether replay helps preserve the pretrained model's general capabilities.

\datuminstructions

\textbf{Generalization across action representations.}\label{sec:convention-training} Varying the action representation during SFT had little effect on standard LIBERO but substantially improved success when we shifted the coordinate origin. To isolate the effect of this variation, we trained two agents on the same physical trajectories. One used a fixed representation for arm movements, while Datum-4B-SFT used several (Section~\ref{sec:conventions}). We held the replay data, LoRA settings, and training schedule fixed. With the standard representation, the agents solved 585 and 595 of 800 trials, respectively. When we shifted the coordinate origin, the agent trained with a fixed representation solved just 11 of 100 trials, while Datum solved 86 (Figure~\ref{fig:instructions}a).

Varying how arm movements were encoded during SFT also helped Datum generalize to a new mapping between gripper commands and actions. Datum had seen other shifts in the coordinate origin during training, but both agents had always used the same commands to open and close the gripper. We reversed these commands only at evaluation and described the change in the system prompt. To see how this ability developed during SFT, we evaluated both agents on the same 100 LIBERO-Spatial and LIBERO-Object trials at four checkpoints (Figure~\ref{fig:instructions}b). From the first quarter of training to the final checkpoint, success rose from \textbf{54\% to 94\%} for Datum and fell from \textbf{61\% to 1\%} for the agent trained with a fixed representation. This decline suggests that the agent increasingly relied on a fixed mapping from physical actions to commands, even when the system prompt defined those commands differently.

Datum could adapt to the reversal by switching the roles of two familiar values, $+1$ and $-1$. We next tested whether it could also adjust the magnitude of its gripper commands. We restored the original signs and required $+5$ or above to open the gripper and $-5$ or below to close it. With the threshold rule alone, Datum-4B-SFT failed all 100 trials. We then added a seven-step example to the system prompt showing how to close the gripper with $-5$, maintain the grasp with $0$, and release the object with $+5$. With this example, Datum-4B-SFT succeeded in 91 of the same 100 trials (Appendix~\ref{app:controls}).

\par\smallskip\noindent
\begin{minipage}[c]{0.555\linewidth}
\textbf{Learning from recovery examples.} We next tested whether the agent benefits from seeing how to recover from errors that rarely occur in scripted demonstrations. For comparison, we trained a second agent on demonstrations generated without perturbing the scripted actions (Section~\ref{sec:recovery}). We kept the number of examples and SFT updates fixed.
\end{minipage}\hfill%
\begin{minipage}[c]{0.41\linewidth}
\captionsetup{type=table}
\centering
\caption{\textbf{Task success after SFT.} Both agents learn from corrections to naturally occurring errors. Datum also learns from corrections to errors we inject during data collection.}
\label{tab:script-perturbations}
{\small\renewcommand{\arraystretch}{1.12}
\setlength{\tabcolsep}{3pt}
\begin{tabular*}{\linewidth}{@{}l@{\extracolsep{\fill}}rr@{}}
\toprule
Benchmark & No injected errors & Datum \\
\midrule
LIBERO & 72.8\% & 74.3\% \\
LIBERO-Plus & 59.6\% & 63.6\% \\
\bottomrule
\end{tabular*}}
\end{minipage}\par

Adding corrections for injected errors improved success on both benchmarks, with a larger gain on LIBERO-Plus (Table~\ref{tab:script-perturbations}). On this benchmark, Datum solved 32 additional episodes out of 784.

To test whether these gains reflected better recovery, we evaluated each agent twice from the same initial states, once with and once without a disturbance. We offset an arm movement, caused the gripper to drop an object, or moved an object during execution. Across 550 trials, disturbances reduced success by 2.2 percentage points for Datum and 4.4 points for the agent trained without injected errors (Appendix~\ref{app:disturbances}). It remains unclear how much of the gain on LIBERO-Plus can be attributed to better recovery.

\par\smallskip\noindent
\begin{minipage}[c]{0.555\linewidth}
\textbf{Preserving general capabilities through replay.} Replay improved accuracy on general benchmarks without reducing LIBERO success (\mbox{Table~\ref{tab:replay-ablation}}). We trained two Datum-4B agents at 25\% of the full SFT budget. For one agent, we supplemented the robot demonstrations with general questions and the pretrained model's answers. With replay, mean accuracy rose by 10.2 percentage points across the four benchmarks, and the agent completed seven more LIBERO trials.
\end{minipage}\hfill%
\begin{minipage}[c]{0.41\linewidth}
\captionsetup{type=table}
\centering
\caption{\textbf{Effect of replay at 25\% of the full SFT budget.} We report mean accuracy across the four benchmarks in Table~\ref{tab:retention} and the success rate on the same 200 LIBERO trials for both Datum-4B agents.}
\label{tab:replay-ablation}
{\small\renewcommand{\arraystretch}{1.12}
\setlength{\tabcolsep}{3pt}
\begin{tabular*}{\linewidth}{@{}l@{\extracolsep{\fill}}cc@{}}
\toprule
Training data & \shortstack{General\\accuracy (\%)} & \shortstack{LIBERO\\success (\%)} \\
\midrule
Without replay & 57.1 & 46.5 \\
With replay & \textbf{67.3} & \textbf{50.0} \\
\bottomrule
\end{tabular*}}
\end{minipage}\par

\subsection{What Does RL Add Beyond SFT?}
\label{sec:outcome}

\datumrl

Section~\ref{sec:main-results} showed that online RL improved Datum-4B's overall success rate on LIBERO. To understand what the agent learned from further interaction, we ask two questions. Does online RL help the agent execute skills learned during SFT more reliably? Can it also teach the agent skills that were absent from its demonstrations?

\textbf{Which familiar tasks benefit most from RL?} During SFT, Datum-4B saw demonstrations of all 40 tasks in our evaluation. We first examined how the gains from online RL varied across the four suites. After 40 updates, success rates rose in every suite (Figure~\ref{fig:rl}a). The largest gain was on LIBERO-10, where success rose by 13 percentage points, compared with 2.4 to 5 points on the other three suites. The multi-stage tasks in LIBERO-10 require the agent to combine skills it practiced during SFT, such as turning on a stove and placing a pot on it. These results suggest that online RL can help the agent complete long-horizon tasks more reliably when it already knows the individual skills.

To test whether the gains depended on practicing the exact layouts used for evaluation, we ran a separate experiment. For each task, we used 30 of the 50 initial states for RL and held out the other 20. After 20 updates, success on the 800 held-out trials rose from 74.4\% to 80.3\% (Appendix~\ref{app:skill}, Table~\ref{tab:knob}). The gains thus extended to familiar tasks in layouts the agent had never encountered during RL.

On a long-horizon task, even an agent that chooses the right sequence of actions can fail if it executes a single step incorrectly. To examine one skill in isolation, we used a LIBERO task that requires only turning on the stove. Datum-4B succeeded in 8 of 20 held-out trials after SFT and 16 of the same 20 trials after RL (Figure~\ref{fig:rl}b). More reliable execution of individual skills could thus explain part of the improvement on multi-stage tasks.

\textbf{Can RL teach a skill missing from the demonstrations?}\label{sec:knob} We used the same stove task to compare improving an existing skill with learning it from interaction alone. We removed all 5,157 knob-turning examples from the SFT data and trained a second agent. Both agents could practice all 40 tasks, including the two stove tasks, during 20 RL updates.

Without knob-turning demonstrations, the agent failed to turn on the stove in all 20 held-out trials both before and after RL (Figure~\ref{fig:rl}b). On the 38 tasks that did not require knob turning, both agents improved. After RL, the agent trained with knob-turning examples completed 606 of 760 trials, and the agent trained without them completed 605 (Figure~\ref{fig:rl}c). The second agent could still benefit from RL on other tasks, but we found no evidence that it acquired the missing skill within 20 updates.

These results suggest that a high overall success rate can mask a cold-start problem for an individual skill. Our RL procedure compares successful and failed attempts from the same initial state (Appendix~\ref{app:cost}). If every attempt fails, the agent receives no signal from that state about which actions to reinforce. Demonstrations may therefore be especially valuable for skills the agent rarely performs successfully, even when it already solves most tasks.
\section{Conclusion}
\label{sec:conclusion}

We introduced Datum, a simple approach to training native robot-use agents with scripted demonstrations from simulation. Each demonstration pairs robot commands with the reasoning behind them. With SFT alone, Datum-4B matched PEAR-27B on LIBERO at about $1/880$ of PEAR's estimated training cost on this benchmark. The same model also performed pick-and-place tasks on a real robot without further training. Our findings suggest that demonstrations can teach skills that are difficult to learn from task rewards alone. Online RL can then help agents use these skills more reliably, especially when a task requires several of them in sequence.

\section{Limitations and Open Questions}
\label{sec:discussion}

\textbf{Balancing SFT and online RL.} We used the same two-stage training schedule for all tasks and tested the effect of withholding demonstrations for a single skill. In practice, an agent may be ready to refine one skill through interaction while still needing demonstrations to acquire another. How should we balance SFT and online RL as an agent's skills develop at different rates?

\textbf{Improving the sample efficiency of online RL.} In our online RL experiments, the agent received a binary reward based on whether it completed the entire task, with no credit for partial progress. In a pick-and-place task, an agent that grasps the object but fails to place it receives the same reward as one that misses the grasp entirely. Could intermediate rewards for completing individual steps help agents acquire new skills with fewer interactions and reduce their reliance on demonstrations?

\textbf{Sim-to-real transfer over longer horizons.} Our real-world evaluation covered two variants of pick-and-place on a single robot arm. Longer tasks pose an additional challenge because small errors at one stage can affect every stage that follows. Do the gains from online RL on multi-stage tasks in simulation carry over to real robots with different designs?

\begingroup
\clearpage
\interlinepenalty=10000
\bibliographystyle{unsrtnat}
\bibliography{references}
\endgroup

\appendix
\fontsize{9.6}{11.5}\selectfont
\clearpage
\section*{Guide to the appendices}
\begingroup
\renewcommand{\arraystretch}{1.12}
\begin{tabular*}{\linewidth}{@{}l@{\extracolsep{\fill}}r@{}}
\toprule
\textbf{Research question} & \textbf{Page}\\
\midrule
\hyperref[app:probe]{\textbf{\ref*{app:probe}}\quad Can a pretrained model start learning from rewards or improve with better prompts?} & \pageref{app:probe}\\
\hyperref[app:data]{\textbf{\ref*{app:data}}\quad How do we generate demonstrations and build the SFT dataset?} & \pageref{app:data}\\
\hyperref[app:cost]{\textbf{\ref*{app:cost}}\quad How do we train the agents and compare training and inference costs?} & \pageref{app:cost}\\
\hyperref[app:transfer]{\textbf{\ref*{app:transfer}}\quad How well do the agents perform in simulation and on a real robot?} & \pageref{app:transfer}\\
\hyperref[app:sft-analysis]{\textbf{\ref*{app:sft-analysis}}\quad How do action representations, recovery examples, and replay affect performance?} & \pageref{app:sft-analysis}\\
\hyperref[app:skill]{\textbf{\ref*{app:skill}}\quad Can online RL teach a skill missing from the demonstrations?} & \pageref{app:skill}\\
\bottomrule
\end{tabular*}
\endgroup

\section{Robot control before supervised fine-tuning}
\label{app:probe}

We first ask whether a pretrained 4B model can succeed often enough to start learning from rewards. We then test how much the pretrained 27B model used in PEAR improves when we add object positions and control rules to the prompt while keeping its weights fixed.

\subsection{Can online RL start from the pretrained 4B model?}
\label{sec:startup}

PEAR needs both successful and failed attempts from the same initial state to update its policy. It uses group relative policy optimization~\cite{pear,grpo} to compare each attempt's binary reward with the mean reward of the group. If all attempts succeed or all fail, every advantage in the group is zero.

\textbf{Starting with PEAR's settings.} We tested Qwen3.5-4B~\cite{qwen} on LIBERO~\cite{libero} using PEAR's standard prompt and full interaction history. We needed 128 groups with both outcomes for the first update. Of 244 groups of eight attempts, 240 contained only failures and four contained one success each. After 1,952 attempts and 47.9 H200-hours, only four groups qualified.

\textbf{Fewer groups per update.} We next tested whether training could start within the GPU budget used for SFT. We required only 16 groups with both outcomes and supplied only the current observation and instructions, as in our runs after SFT (Section~\ref{sec:outcome}). Even with these changes, we could not complete a single update within 37.5 H100-equivalent GPU-hours.

\subsection{How much can a better prompt improve control?}
\label{app:prompts}
\label{sec:prompt-study}

We tested whether errors in locating objects and converting image positions into robot movements could explain some of the gap between PEAR and its pretrained backbone, Qwen3.8-27B~\cite{qwen38}. Across the LIBERO tasks, the model reached for the right type of object in 15 of the 22 first grasps we observed on trial~0. Its median horizontal error was 5.3\,cm, compared with 3.2\,cm for PEAR.

\textbf{What we changed.} We kept the model fixed and added control rules, object positions, or both to the default prompt. The default specifies units and camera orientations for two $512\times512$ images. The \emph{Rules} prompt adds camera scales, table height, the wrist camera offset, and instructions for the coordinate axes and gripper. Two examples show how to convert pixels to centimeters and check a grasp using finger separation. The \emph{Positions} prompt gives each object's origin in the robot base frame to the nearest 0.1\,cm at every step. It provides no orientations or bounding boxes.

\textbf{Locating the target.} To separate localization from movement, we asked the model to estimate the target's horizontal position without moving. Its estimate was within 6\,cm in 27 of 104 frames with the default prompt and 71 with \emph{Rules}. PEAR met the same criterion in 77 frames.

\textbf{Completing the task.} We evaluated all four prompts and PEAR-27B on the same 120 initial states (trials 0--2 of all 40 tasks). We used a temperature of 1.0 and top-$p$ sampling with $p=0.95$ in all five conditions. Object positions alone raised the number of successes from 1 to 40. The rules added 19 successes without positions and 18 with them (Figure~\ref{fig:probe} and Table~\ref{tab:probe}). Together, the additions closed 62\% of the gap to PEAR (95\% stratified bootstrap interval, 51--73\%).

\datumprobe

\par\noindent\begin{minipage}{\linewidth}
\captionsetup{type=table}
\centering
\caption{\textbf{Effect of prompt information on LIBERO success.} Each suite column gives the number of successes in 30 episodes. All four prompt variants use the same pretrained Qwen3.8-27B model.}
\label{tab:probe}
{\small\renewcommand{\arraystretch}{1.13}
\begin{tabular*}{\linewidth}{@{}l@{\extracolsep{\fill}}rrrrrr@{}}
\toprule
\textbf{Condition} & Spatial & Object & Goal & LIBERO-10 & Total & Success \\
\midrule
Default prompt & 0 & 1 & 0 & 0 & 1/120 & 0.8\% \\
Rules & 6 & 6 & 6 & 2 & 20/120 & 16.7\% \\
Positions & 6 & 21 & 8 & 5 & 40/120 & 33.3\% \\
\textbf{Rules and positions} & 19 & 17 & 11 & 11 & 58/120 & \textcolor{lagoon}{\textbf{48.3\%}} \\
\midrule
PEAR-27B & 28 & 30 & 20 & 15 & 93/120 & 77.5\% \\
\bottomrule
\end{tabular*}}
\end{minipage}\par

\textbf{Lifting an object before completing a task.} We also checked whether the model could lift an object by at least 3\,cm even when it failed to complete the task. With both prompt additions, Qwen3.8-27B lifted an object in 40 of its 62 unsuccessful episodes. On trial~0 of each task, Qwen3.8-27B lifted an object in 32 of 40 episodes and Qwen3.5-4B in eight. On these 40 trials, the 4B model completed no tasks with the default prompt, the rules alone, or both additions.

\section{How we generate the SFT data}
\label{app:data}

We train Datum-4B to explain and execute robot movements while preserving the pretrained model's general capabilities. Robot demonstrations account for 70\% of the training records. The remaining 30\% pair general questions with the pretrained model's answers. We describe how we generate both types of examples and then show the targets used for SFT.

\subsection{Scripted skills and training layouts}
\label{app:skills-layouts}

We use six scripted skills to generate demonstrations for the 40 LIBERO tasks in our evaluation. These demonstrations cover 2,543 training layouts. The scripts can pick and place objects, open and close drawers, close doors, turn knobs, and push objects. Some tasks require two skills in sequence.

\clearpage
\textbf{Separating training and evaluation layouts.} We exclude layouts that closely resemble any evaluation layout in the same scene. For each object, we find the nearest object of the same class in the evaluation layout. We reject the proposed layout if all distances are below 2\,cm for any one evaluation layout. For every retained layout, at least one distance was 2.19\,cm or more in each comparison.

\textbf{Checking the scripts.} We verify each proposed correction by letting the script continue the task (Section~\ref{sec:recovery}). A script can fail if a required pose lies outside the arm's reach. For skills other than pick-and-place and for two-skill sequences, 77--94\% of proposed labels pass this check.

\subsection{Varying the action representation and prompt wording}
\label{app:representation-sampling}

To teach the model to express the same movement in different ways, we vary the action representation and update the prompt, reasoning, and command together. We leave 25\% of robot examples unchanged. In 71\%, we change how values are encoded or interpreted. In the remaining 4\%, we change only the wording of the prompt.

For the 75\% of examples selected for augmentation, we sample the changes below independently. We also vary the wording and order of the instructions in the system prompt.

\par\smallskip\noindent
\begin{tabular*}{\linewidth}{@{}l@{\extracolsep{\fill}}l@{}}
\toprule
\textbf{Change} & \textbf{Sampling rule} \\
\midrule
Shift the origin & Probability 0.5. The minimum shift is 10\,cm. \\
& The $x$ and $y$ offsets are within $\pm50$\,cm and the $z$ offset ranges from $-20$ to $40$\,cm. \\
Rotate the axes & We choose $0^\circ$, $90^\circ$, $180^\circ$, or $270^\circ$ with probabilities 0.4, 0.2, 0.2, and 0.2. \\
Use degrees & Probability 0.3 \\
Rename fields & Probability 0.5 \\
Use absolute targets & Probability 0.3 \\
\bottomrule
\end{tabular*}\par

\subsection{Replay data and the training mixture}
\label{app:replay-data}

Replay gives the model practice answering general questions during robot training. To avoid overlap with the evaluation benchmarks used by PEAR~\cite{pear}, we removed 87 questions using exact and 8-gram text matching, exact image matching, and difference hashing. The remaining 12,400 questions included 6,000 text-only questions from public sources and 6,400 image--text questions from 18 subsets of The Cauldron~\cite{laurencon2024idefics}.

We asked the pretrained Qwen3.5-4B model to answer each question. We excluded 913 responses. Of these, 888 were cut off at the 16,384-token limit and 25 did not follow the required reasoning format. We kept the remaining 11,487 responses without filtering for correctness. Table~\ref{tab:mixture} distinguishes the number of distinct examples from the number of records sampled for training.

\par\noindent\begin{minipage}{\linewidth}
\captionsetup{type=table}
\centering
\caption{\textbf{Training data for Datum-4B-SFT.} We sampled 24,708 records from each of the four LIBERO suites in our evaluation. Each distinct robot observation--action pair appears at most twice.}
\label{tab:mixture}
{\small\renewcommand{\arraystretch}{1.13}
\begin{tabular*}{\linewidth}{@{}l@{\extracolsep{\fill}}rrr@{}}
\toprule
\textbf{Source} & \textbf{Distinct examples} & \textbf{Training records} & \textbf{Generation cost} \\
\midrule
Scripted robot actions & 69,177 & 98,832~(70\%) & $\sim$415 CPU core-hours \\
General queries and responses & 11,487 & 42,357~(30\%) & 4.33 H200-hours \\
\bottomrule
\end{tabular*}}
\end{minipage}\par

\clearpage
\subsection{Examples of reasoning and action targets}
\label{app:target-examples}

We use a single pick-and-place task to illustrate how the script turns simulator measurements into reasoning and a JSON command. The first two examples describe the same approach to an object in different coordinate frames. The third shows how the robot recovers from a missed grasp. Each example includes an excerpt from the template, the corresponding reasoning, and the full command.

\begingroup
\newcommand{\datumslot}[1]{\textcolor{lagoon}{\texttt{\{#1\}}}}
\newenvironment{datumrecord}{%
  \par\vspace{4pt}\noindent\begin{minipage}{\linewidth}%
  \setlength{\parskip}{3pt}\fontsize{9.1}{10.8}\selectfont\raggedright
  {\color{lagoon!55}\hrule height .45pt}\vspace{1pt}%
}{%
  \par\vspace{4pt}{\color{lagoon!55}\hrule height .45pt}\end{minipage}\par\vspace{4pt}}
\newcommand{\datumfield}[1]{\noindent\hangindent=48bp\hangafter=1\relax
  \makebox[48bp][l]{\color{lagoon}\sffamily\bfseries\footnotesize #1}}
\newcommand{\datumcmd}{\par\datumfield{Command}\begingroup\fontsize{8.0}{10.1}\selectfont\ttfamily}
\newcommand{\datumendcmd}{\par\endgroup}

\textbf{Approaching the object.} The robot must position its open gripper above a box of chocolate pudding (Section~\ref{sec:scripted-actions}). The script uses simulator poses to locate the box and the grasp point relative to the midpoint between the fingers. The VLM must infer these offsets from camera images and robot state.

\begin{datumrecord}
\datumfield{Template}
The fingers are open, \datumslot{width} cm apart, holding nothing; the \datumslot{object} is \datumslot{rise} cm above its starting height. The object to grasp \datumslot{order} is the \datumslot{object}; it goes \datumslot{prep} the \datumslot{destination}. From the images, it is \datumslot{tx} cm in x and \datumslot{ty} cm in y from the tool point, and the point to grasp it is \datumslot{gx} cm in x, \datumslot{gy} cm in y and \datumslot{gz} cm in z from the tool point. I move the open gripper to \datumslot{height} cm above that point.

\datumfield{Example}
The fingers are open, 8.0 cm apart, holding nothing; the chocolate pudding is 0.0 cm above its starting height. The object to grasp first is the chocolate pudding; it goes in the basket. From the images, it is 5.8 cm in x and -1.6 cm in y from the tool point, and the point to grasp it is 9.8 cm in x, -1.6 cm in y and -23.3 cm in z from the tool point. I move the open gripper to 12 cm above that point.
\datumcmd
\verb|{"arm":{"x":9.8, "y":-1.6, "z":-11.3, "roll":0, "pitch":0, "yaw":0}, "gripper":{"width":0}}|
\datumendcmd
\end{datumrecord}

The box is 5.8\,cm away along $x$, and the grasp point is 4\,cm farther along that axis. The horizontal displacement is therefore $\Delta x=9.8$\,cm. The grasp point is 23.3\,cm below the fingers. To stop 12\,cm above it, the gripper must move down by 11.3\,cm ($\Delta z=12-23.3=-11.3$\,cm).

\textbf{Expressing the same movement in a rotated frame.} We rotate the axes by $90^\circ$ while keeping the images and physical movement fixed. Figure~\ref{fig:supervision}b shows the axes from above. The prompt describes them in the external camera image, where the default $+x$ points down and $+y$ points left. The script keeps the original reasoning and adds the conversion from $(9.8,-1.6)$ to $(-1.6,-9.8)$\,cm.

\begin{datumrecord}
\datumfield{Template}
The notes say: \datumslot{quoted rules} So the usual +x is \datumslot{axis1} here and the usual +y is \datumslot{axis2}: the horizontal change is \datumslot{field1} \datumslot{value1}, \datumslot{field2} \datumslot{value2} in cm.

\datumfield{Example}
The notes say: ``The base frame here is turned 90 degrees about +z from the robot's usual one, so x and y point along other directions than usual; the camera lines give them.'' ``+x points toward the left of the image and +y toward its top.'' So the usual +x is -y here and the usual +y is +x: the horizontal change is x -1.6, y -9.8 in cm.
\datumcmd
\verb|{"arm":{"x":-1.6, "y":-9.8, "z":-11.3, "roll":0, "pitch":0, "yaw":0}, "gripper":{"width":0}}|
\datumendcmd
\end{datumrecord}

\begin{samepage}
\textbf{Recovering from a missed grasp.} To demonstrate how to recover, we make the fingers close 3\,cm off target (Figure~\ref{fig:supervision}c). The simulator reports no contact with the box. We exclude the action that caused the miss and pair the next observation with the explanation and command below. The command reopens the fingers (\texttt{width} $=+1$) and raises the gripper 5\,cm.

\begin{datumrecord}
\datumfield{Template}
The close missed the \datumslot{object}, so nothing is held. I open the fingers and rise \datumslot{height} cm to align again.

\datumfield{Example}
The close missed the chocolate pudding, so nothing is held. I open the fingers and rise 5 cm to align again.
\datumcmd
\verb|{"arm":{"x":0, "y":0, "z":5.0, "roll":0, "pitch":0, "yaw":0}, "gripper":{"width":1}}|
\datumendcmd
\end{datumrecord}
\end{samepage}

\textbf{General replay.} For general questions, we use the pretrained VLM's own response without adding any robot instructions. One prompt from \href{https://huggingface.co/datasets/HuggingFaceH4/no_robots}{No~Robots} reads, ``Reword this figurative expression in plain, literal English. My teacher is a walking encyclopedia.'' We keep the model's reasoning and its final answer, ``My teacher knows a lot of information.''
\endgroup

\clearpage
\section{Training and computational cost}
\label{app:cost}

We compare the training and inference costs of Datum-4B and PEAR-27B on LIBERO (Table~\ref{tab:standard}). We also test whether the same additional GPU time is better spent on online RL or continued SFT.

\subsection{Training Datum-4B}
\label{app:training}

\textbf{Supervised fine-tuning.} We train Qwen3.5-4B on the mixture in Table~\ref{tab:mixture} for 13,383 steps (1.52 epochs). We use LoRA ($r=64$, $\alpha=128$) on the vision encoder and language model, a global batch of 16 across eight A800s, and a learning rate of $5\times10^{-5}$.

\textbf{Online RL.} We train on all 40 tasks with a binary reward for completion. Following PEAR~\cite{pear}, we sample from the 2,000 standard evaluation states and make eight attempts per state. After collecting 16 groups that each contain both successes and failures, we update all parameters using group relative policy optimization~\cite{grpo}. Appendix~\ref{app:skill} describes a separate test on held-out states.

We merge the LoRA adapters before RL. Two A800s update the model at a learning rate of $10^{-6}$ and six collect rollouts. We chose update 40 as the final checkpoint in advance (Table~\ref{tab:budget}).

\subsection{Comparing training costs on LIBERO}
\label{app:compute}

\textbf{GPU time.} We convert GPU time to H100-equivalent hours using peak dense BF16 throughput. One A800-hour counts as 0.3155 H100-hours and one H200-hour as one H100-hour. Actual runtimes on H100s may differ. We exclude script development, evaluation, and exploratory runs. Generating robot examples took about 415 CPU core-hours, reported separately.

\textbf{Datum training cost.} Replay generation (4.33 H200-hours) and SFT (about 105.3 A800-hours) cost 37.5 H100-equivalent GPU-hours. The 40 RL updates added 293.4 A800-hours (92.6 H100-equivalent GPU-hours), bringing the total to 130.1.

\phantomsection\label{app:pear-cost}\textbf{PEAR training cost.} PEAR~\cite{pear} reports about 50,000 H100-equivalent GPU-hours for LIBERO and RoboDojo together and estimates 30,000 with updated software. We use the reported cost of the original run. Of 340 updates, 225 ran on LIBERO and 115 on RoboDojo. Assuming equal cost per update, we estimate $50{,}000\times225/340\approx33{,}000$ H100-equivalent GPU-hours for LIBERO. Both ratios in Figure~\ref{fig:overview} use this rounded estimate.

\par\noindent\begin{minipage}{\linewidth}
\captionsetup{type=table}
\centering
\caption{\textbf{Cumulative training cost and success on 2,000 LIBERO trials.} Costs include replay generation and SFT.}
\label{tab:budget}
{\small\renewcommand{\arraystretch}{1.1}
\begin{tabular*}{\linewidth}{@{}l@{\extracolsep{\fill}}rrrrr@{}}
\toprule
& SFT & 10 updates & 20 updates & 30 updates & 40 updates \\
\midrule
H100-equivalent GPU-hours & 37.5 & 58.2 & 80.2 & 105.8 & 130.1 \\
Episodes solved & 1,485 & 1,555 & 1,595 & 1,622 & 1,612 \\
\bottomrule
\end{tabular*}}
\end{minipage}\par

\par\smallskip\noindent
\begin{minipage}[c]{0.51\linewidth}
\textbf{Online RL or continued SFT?} We compared the first 10 RL updates with 0.94 epochs of continued SFT at the same cost. RL yielded 70 more successes, compared with 44 for SFT on the original data and 20 on new data (Table~\ref{tab:matched}). We did not run a matched comparison at 40 updates.
\end{minipage}\hfill%
\begin{minipage}[c]{0.46\linewidth}
\captionsetup{type=table}\centering
\caption{\textbf{Equal training budgets.} Each run used about 20.7 additional H100-equivalent GPU-hours. Gains are relative to SFT (1,485 successes in 2,000 trials).}
\label{tab:matched}
{\small\renewcommand{\arraystretch}{1.12}
\setlength{\tabcolsep}{2.5pt}
\begin{tabular*}{\linewidth}{@{}l@{\extracolsep{\fill}}rr@{}}
\toprule
Training & Solved & Gain \\
\midrule
SFT, original data & 1,529 & $+44$ \\
SFT, new data & 1,505 & $+20$ \\
RL, 10 updates & 1,555 & $+70$ \\
\bottomrule
\end{tabular*}}
\end{minipage}\par

\subsection{Inference cost per episode}
\label{app:inference}

We ran each agent on eight A800s over the same 200 LIBERO episodes (trials 0--4 per task). PEAR-27B and Datum-4B-SFT each used four two-GPU replicas with up to 32 concurrent episodes per replica. Datum-4B-SFT+RL used eight single-GPU replicas with up to 25 each. We multiplied elapsed time in seconds by eight and divided by 200, counting simulator waits and failed episodes (Table~\ref{tab:standard}).

PEAR retains earlier images and commands. Tang et al.~\cite[Appendix~B]{pear} report that PEAR-27B reached its 256k-token limit in 19\% of LIBERO-Goal episodes and 33\% of LIBERO-10 episodes. Datum uses only the current observation and instructions, about 1,890 input tokens per step.

In separate measurements, PEAR-27B generated about 3,300 tokens per step. On one A800 running 32 environments (trials 5--9), Datum-4B-SFT and Datum-4B-SFT+RL generated 281 and 276 tokens per step, respectively. Peak memory use was 20.7\,GiB in BF16.

\clearpage
\section{Evaluation in simulation and on a real robot}
\label{app:transfer}

We evaluate task success on LIBERO, robustness to changes in the task and scene, transfer to a real robot, and retention of general capabilities (Section~\ref{sec:main-results}).

\subsection{Performance on standard LIBERO tasks}
\label{app:standard}

Table~\ref{tab:libero-suites} breaks down the overall success rate by task suite. For both Datum agents, we set the temperature and top-$p$ to 1.0, disabled top-$k$ filtering, and used the same lenient JSON parser. We report one training run per model.

To isolate the effect of SFT, we evaluated Qwen3.5-4B on the same 200 trials (trials 5--9 per task) before and after training. The model succeeded in 1 trial before SFT and 155 afterward.

\par\noindent\begin{minipage}{\linewidth}
\captionsetup{type=table}
\centering
\caption{\textbf{Success rates (\%) on LIBERO.} Each suite has 10 tasks with 50 initial states per task. Overall success is the mean across suites. Baseline scores come from Tang et al.~\cite[Table~2]{pear}, who call LIBERO-10 LIBERO-Long. Medium and max refer to GPT reasoning effort. We evaluate Datum-4B after SFT and after 40 additional RL updates.}
\label{tab:libero-suites}
{\small\renewcommand{\arraystretch}{1.08}
\setlength{\tabcolsep}{3pt}
\begin{tabular*}{\linewidth}{@{}l@{\extracolsep{\fill}}rrrrr@{}}
\toprule
Agent & Spatial & Object & Goal & LIBERO-10 & Overall \\
\midrule
$\pi_{0.5}$ (VLA) & 98.8 & 98.2 & 98.0 & 92.4 & 96.9 \\
\midrule
GPT-6.1 Sol (medium) & 22.8 & 69.2 & 58.2 & 42.2 & 48.1 \\
GPT-6.1 Sol (max) & 78.8 & 83.4 & 76.8 & 65.8 & 76.2 \\
GPT-6 Astra (medium) & 26.0 & 67.0 & 59.4 & 44.6 & 49.3 \\
GPT-6 Astra (max) & 82.6 & 82.2 & 80.2 & 77.4 & 80.6 \\
\midrule
Qwen3.8-27B (PEAR base) & 1.2 & 1.8 & 2.8 & 0.4 & 1.6 \\
PEAR-27B & 85.8 & 97.0 & 61.4 & 53.2 & 74.4 \\
\midrule
Datum-4B-SFT & 84.0 & 97.0 & 73.6 & 42.4 & 74.3 \\
Datum-4B-SFT+RL & 89.0 & 99.4 & 78.6 & 55.4 & 80.6 \\
\bottomrule
\end{tabular*}}
\end{minipage}\par

\subsection{Robustness to changes in the task and environment}
\label{app:robustness}

We use LIBERO-Pro to test changes to goals, object positions, instruction wording, and object appearance. LIBERO-Plus tests seven changes, including camera viewpoint and lighting. For each condition, we sampled 28 trials per suite and evaluated all three agents on the same 112 trials. The new goals covered 38 of 40 tasks.

To separate performance on changed tasks from performance on the original tasks, Table~\ref{tab:all-transfer} reports two LIBERO-Pro averages. Figure~\ref{fig:transfer}a uses only the 448 trials with changes. The 560-trial average also includes 112 original trials. Figure~\ref{fig:rl-plus} shows how the gains from online RL varied across LIBERO-Plus conditions.

\par\noindent\begin{minipage}{\linewidth}
\captionsetup{type=table}
\centering
\caption{\textbf{Success rates (\%) under changes to the task and scene.} The four LIBERO-Pro conditions each use 112 trials. The LIBERO-Plus score averages over 784 trials across seven conditions.}
\label{tab:all-transfer}
{\small\renewcommand{\arraystretch}{1.12}
\setlength{\tabcolsep}{2.5pt}
\begin{tabular*}{\linewidth}{@{}l@{\extracolsep{\fill}}rrrrrrr@{}}
\toprule
& \multicolumn{4}{c}{LIBERO-Pro perturbations} & \multicolumn{2}{c}{LIBERO-Pro mean} & LIBERO-Plus \\
\cmidrule(lr){2-5}\cmidrule(lr){6-7}\cmidrule(l){8-8}
Agent & New goal & Swapped & Reworded & Restyled & 448 trials & 560 trials & Overall \\
\midrule
PEAR-27B & 53.6 & 60.7 & 74.1 & 58.9 & 61.8 & 63.8 & 60.3 \\
\midrule
Datum-4B-SFT & \textbf{65.2} & 67.9 & 73.2 & 47.3 & 63.4 & 65.2 & 63.6 \\
Datum-4B-SFT+RL & 61.6 & \textbf{74.1} & \textbf{75.0} & \textbf{62.5} & \textbf{68.3} & \textbf{70.7} & \textbf{73.2} \\
\bottomrule
\end{tabular*}}
\end{minipage}\par

\datumrlplus

\clearpage
\subsection{Transfer to a real robot}
\label{app:physical}

We tested whether an agent trained with a simulated Franka could control a real arm of a different design without further training. The first task tests whether the robot can place a named object in a basket. The second tests whether it can choose the right object and basket by color (Figure~\ref{fig:real}).

\textbf{Observations and commands.} We express the measured gripper pose in the LIBERO coordinate system and convert the model's commands to the real arm's control interface. A fixed calibration for each camera setup aligns the wrist images with the simulated view. The deployment code specifies the crop and pixel offsets. The model receives camera images and robot state without ground-truth object positions.

\textbf{Pick-and-Place.} We ran 20 trials each for the pretrained model and both Datum agents, using the same camera calibration and control interface. A trial succeeded if the robot picked up the requested object and released it into the basket. For each Datum agent, we ran two trials with a baguette and three each with a blue block, a yellow block, a banana, a tube of toothpaste, a bowl, and a strawberry.

\textbf{Color-Matched Pick-and-Place.} We varied whether the instruction named the block, the basket, or neither. The target pair was the same under all three instructions. We tested all three models with four blocks and a yellow basket in every scene. Two conditions also included a pink basket. Success required placing the yellow block in the yellow basket within 40 steps. We counted one interrupted RL trial as a failure.
\par\smallskip
\begingroup
\setlength{\tabcolsep}{0pt}
\renewcommand{\arraystretch}{1.09}
\noindent\begin{tabular*}{\linewidth}{@{}p{.211\linewidth}@{\extracolsep{\fill}}p{.766\linewidth}@{}}
\toprule
\textbf{Target named} & \textbf{Instruction given to the robot} \\
\midrule
\textbf{Yellow block}\newline 5 trials, 2 baskets & \raggedright pick up the yellow block, then put it into the basket that is the same color as this block \tabularnewline[4pt]
\textbf{Yellow basket}\newline 5 trials, 1 basket & \raggedright pick up the block that is the same color as the yellow basket, then put it into the yellow basket \tabularnewline[4pt]
\textbf{Neither}\newline 10 trials, 2 baskets & \raggedright Look at the two baskets and the four blocks on the table. Only one color appears on both a block and a basket. Identify that color first. Pick up only the block of that color and place it into the basket of the same color. Keep this target color throughout the task. \tabularnewline
\bottomrule
\end{tabular*}\par
\endgroup
\smallskip
\textbf{Matching without a color cue.} When the instruction named neither target, we varied the block positions across trials. Only the yellow block had a basket of the same color. Datum-4B-SFT placed the purple block in the pink basket once, and Datum-4B-SFT+RL did so three times.

\subsection{General capabilities after robot training}
\label{app:general}

To assess whether robot training affected general capabilities, we selected four benchmarks from PEAR's evaluation suite~\cite[Table~6]{pear}. We used 400 ERQA questions, 900 questions from the MMMU validation set, and 100 RealWorldQA questions. For GPQA Diamond, we used the first 100 questions and sampled eight responses per question. Table~\ref{tab:retention} compares the pretrained Qwen3.5-4B model with both Datum agents. Each benchmark contributes equally to mean accuracy.

\clearpage
\section{How the SFT data affect performance}
\label{app:sft-analysis}

We examine how three choices in SFT affect behavior (Section~\ref{sec:promptable}). We test whether varying action representations helps agents follow new control rules, whether recovery examples help them correct errors, and whether replay preserves general capabilities.

\subsection{Adapting to new action representations}
\label{app:controls}
\label{sec:gripper-threshold}

We kept the task, initial scene, and model weights fixed and changed either the coordinate frame for arm movements or the gripper commands (Table~\ref{tab:control}).

\textbf{Gripper commands.} Reversing the signs swaps the roles of $-1$ and $+1$. The threshold rule preserves the signs but requires $-5$ or below to close and $+5$ or above to open. Intermediate values leave the gripper unchanged.

\par\noindent\begin{minipage}{\linewidth}
\captionsetup{type=table}
\centering
\caption{\textbf{Successes under different control rules.} Each condition uses the same 100 LIBERO episodes (trials 0--4 of Spatial and Object). We edit the relevant part of Datum's system prompt. For PEAR, we append a description of the change except in the origin-shift test. The models also use different backbones.}
\label{tab:control}
{\small\renewcommand{\arraystretch}{1.13}
\begin{tabular*}{\linewidth}{@{}l@{\extracolsep{\fill}}rrr@{}}
\toprule
\textbf{Evaluation condition} & \textbf{Datum-4B-SFT} & \textbf{Datum-4B-SFT+RL} & \textbf{PEAR-27B} \\
\midrule
Default & 91 & \textbf{93} & 89 \\
Shifted origin & 86 & \textbf{93} & 78 \\
Tool-frame axes & 58 & \textbf{75} & \textbf{75} \\
Reversed gripper sign & 94 & \textbf{96} & 93 \\
Gripper threshold ($\pm5$) & 0 & 1 & \textbf{90} \\
\bottomrule
\end{tabular*}}
\end{minipage}\par

\textbf{Coordinate frames.} In Figure~\ref{fig:instructions}a, we shifted the origin by $(+40,-30,+20)$\,cm. Datum had seen other shifts during SFT. When the axes rotated with the wrist, Datum-4B-SFT+RL solved 75 of 100 trials if the prompt described the new frame and none otherwise.

\textbf{Quoting the control rule during SFT.} At one quarter of the SFT budget, omitting the quotation reduced success from 54 to 1 of 100 trials with reversed gripper commands. The drop was smaller with a shifted origin (56 to 53 of 100) and standard controls (100 to 95 of 200).

\textbf{Understanding a rule and applying it.} We tested the new gripper threshold in two text-only tasks. In one, the model chose the correct command from four options. In the other, it wrote the command itself.

Each test used 30 pairs of questions. To receive credit for a pair, the model had to give the correct commands for both opening and closing the gripper. Qwen3.5-4B and Datum-4B-SFT+RL scored similarly on the multiple-choice test (97\% and 93\%, respectively) but differed on command generation (93\% vs.\ 27\%). Qwen3.8-27B and PEAR-27B scored 100\% on both tests.

\textbf{Adding a worked example.} With the seven-step grasp example from Section~\ref{sec:promptable}, Datum-4B-SFT and Datum-4B-SFT+RL solved 91 and 95 of 100 threshold trials, respectively. When the axes rotated with the wrist, however, an example reduced success for Datum-4B-SFT+RL (Figure~\ref{fig:worked-example}).

\datumworkedexample

\clearpage
\subsection{Recovery from execution errors}
\label{app:disturbances}

We tested whether training on deliberately induced errors improved overall performance and whether it helped the agent recover from a disturbance during execution.

\textbf{Errors during data collection.} We compared Datum-4B-SFT with an agent trained without random perturbations or deliberate errors (Section~\ref{sec:recovery}). Both agents saw corrections for mistakes that occurred naturally. We held the number of examples and SFT updates fixed. In addition to the results in Table~\ref{tab:script-perturbations}, we compared the agents on 560 LIBERO-Pro trials, including the original tasks. Success rose from 63.2\% without injected errors to 65.2\% with them.

\textbf{Disturbances during evaluation.} To isolate the effect of a disturbance, we ran 550 paired trials per agent. Each pair started from the same state, with a disturbance in only one of the two runs. We offset an arm movement in 200 trials, caused the gripper to drop an object in 200, and moved an object in 150. Disturbances reduced success by 2.2 percentage points for Datum-4B-SFT and 4.4 points for the agent trained without injected errors.

\subsection{Replay and general capabilities}
\label{app:replay-evaluation}

We asked whether replay could preserve general capabilities without reducing robot performance. We trained two agents at 25\% of the full SFT budget, one with replay and one without. We compared their mean accuracy on the four benchmarks in Appendix~\ref{app:general} and their success on the same 200 LIBERO trials (Table~\ref{tab:replay-ablation}). Replay increased mean accuracy by 10.2 percentage points and yielded seven more successful robot trials at this budget.

\section{The role of prior demonstrations in online RL}
\label{app:skill}

A robot can complete a familiar task in a new layout using skills it already knows. To test whether online RL can also teach a skill missing from the demonstrations, we compared two agents on the same layouts after the same number of RL updates. Only one agent saw knob turning during SFT (Section~\ref{sec:outcome}).

\textbf{Holding out layouts during RL.} The standard 40-update run samples from all 2,000 evaluation states. For this comparison, both agents instead trained for 20 RL updates on trials 20--49 of all 40 tasks. We reserved trials 0--19 for evaluation, giving 800 held-out trials. The agent trained on all demonstrations succeeded in 595 of 800 trials before RL and 642 afterward (Table~\ref{tab:knob}). The 20 RL updates for this agent took 120 A800-hours.

\textbf{Withholding knob-turning demonstrations.} For the second agent, we removed all 5,157 knob-turning examples from the 98,832 robot training records. SFT took about 98 A800-hours, followed by 156 A800-hours for RL. Both agents could practice the two stove tasks during RL.

\textbf{Testing knob turning in isolation.} We chose the single-skill task (LIBERO-Goal, task~7) as the primary test before running the comparison. In the two-stage task (LIBERO-10, task~2), the remaining demonstrations of pot placement assume the stove is already on. Those examples could encourage the agent to skip the first step.

\par\noindent\begin{minipage}{\linewidth}
\captionsetup{type=table}
\centering
\caption{\textbf{Effect of withholding knob-turning demonstrations.} Entries count successes on the same 800 held-out trials before and after 20 online RL updates. Both agents practiced all 40 tasks during RL.}
\label{tab:knob}
{\small\renewcommand{\arraystretch}{1.12}
\begin{tabular*}{\linewidth}{@{}l@{\extracolsep{\fill}}rrrr@{}}
\toprule
& \multicolumn{2}{c}{Without examples} & \multicolumn{2}{c@{}}{With examples} \\
\cmidrule(lr){2-3}\cmidrule(l){4-5}
Task (episodes) & SFT & SFT+RL & SFT & SFT+RL \\
\midrule
Turn on the stove (20) & 0 & 0 & 8 & 16 \\
Turn on the stove and place the pot (20) & 0 & 0 & 10 & 20 \\
Remaining 38 tasks (760) & 580 & 605 & 577 & 606 \\
\midrule
All tasks (800) & 580 & 605 & 595 & 642 \\
\bottomrule
\end{tabular*}}
\end{minipage}\par

\textbf{Effect of prior demonstrations.} On the single-skill task, the agent that saw demonstrations improved from 8 to 16 successes in 20 trials. The agent without those demonstrations had no successes before or after RL. On the 38 tasks that did not require knob turning, it improved from 580 to 605 successes, finishing one success behind the agent that saw all demonstrations. The agent could therefore improve on other tasks even though we found no evidence that it learned to turn the knob within 20 updates.

\end{document}